\def\withauthors{}
\documentclass[journal]{IEEEtran}

\usepackage{amsmath,amssymb}
\usepackage{graphicx}
\usepackage{capt-of}  %
\usepackage[dvipsnames]{xcolor}
\definecolor{figblue}{HTML}{2F6DB0}\definecolor{fignavy}{HTML}{1B3A6B}\definecolor{figorange}{HTML}{D97706}
\definecolor{figred}{HTML}{D11F1F}\definecolor{figpurple}{HTML}{7C3AED}\definecolor{figgreen}{HTML}{15803D}

\usepackage{booktabs}
\usepackage{algorithm}
\usepackage{algpseudocode}
\usepackage{multirow}  %
\usepackage{array}
\usepackage{tabularx}  %
\usepackage{cite}
\usepackage{url}
\usepackage[hidelinks]{hyperref}

\newtheorem{theorem}{Theorem}
\newtheorem{proposition}{Proposition}
\newtheorem{lemma}{Lemma}
\newtheorem{corollary}{Corollary}
\newtheorem{remark}{Remark}

\newenvironment{proof}[1][Proof]{\begin{IEEEproof}[#1]}{\end{IEEEproof}}

\begin{document}

\title{OmniCone: Beyond Dense Depth with Compact Panoramic Geometry for Lightweight Omnidirectional Autonomous Flight}

\ifdefined\withauthors
\author{Jianping~Li,~\IEEEmembership{Senior Member,~IEEE}, Pengfei~Wan, Shaonan~Yu, Zhongyuan~Liu, Xinhang~Xu, Muqing~Cao, Sebastian~Scherer, and Lihua~Xie,~\IEEEmembership{Fellow,~IEEE}%
\thanks{J.~Li, P.~Wan, S.~Yu, Z.~Liu, X.~Xu, and L.~Xie are with the School of Electrical and Electronic Engineering, Nanyang Technological University, Singapore 639798 (e-mail: jianping.li@ntu.edu.sg; elhxie@ntu.edu.sg).}%
\thanks{M.~Cao is with the Singapore University of Technology and Design, Singapore 487372.}%
\thanks{S.~Scherer is with the Robotics Institute, Carnegie Mellon University, Pittsburgh, PA 15213 USA.}%
\thanks{This work has been submitted to the IEEE for possible publication. Copyright may be transferred without notice, after which this version may no longer be accessible.}}
\else
\author{Anonymous Authors}
\fi

\maketitle

\begin{abstract}
We present OmniCone, a framework for omnidirectional flight on small aerial robots. A single compact panoramic free-space field supports local guidance, trajectory generation, and verification. For each angular cone, an ordinal survival function estimates the probability that free space extends to a queried distance. We reduce swept-volume containment in this field to one distance comparison per intersected cone and bound the additional clearance required by finite angular and radial resolution. From four fisheye images, a network predicts the field and proposes stopping trajectories using 2.8\,GMAC per frame. A verification-aware loss penalizes candidates that exceed the predicted bounds. We train the network solely on simulated scenes and public panoramas and deploy it without fine-tuning on the test scenes. We conducted real-world flight experiments in a parking garage and building passages unseen during training. Our quadrotor flew safely at speeds up to 3.1\,m/s. On board, a single low-power RK3588 chip with a 6-TOPS neural processor ran OmniCone at 10\,Hz alongside visual--inertial odometry and flight control. OmniCone reached the goal without collision in 95.0\,\% of 160 closed-loop tasks in Gaussian-splatting twins of eight real scenes, compared with 80.0\,\% for the best of seven baselines. We will open-source our implementation at \url{https://kafeiyin00.github.io/OmniCone/}.
\end{abstract}


\section{Introduction}
\label{sec:intro}

\begin{figure*}[t]
  \centering
  \includegraphics[width=\textwidth]{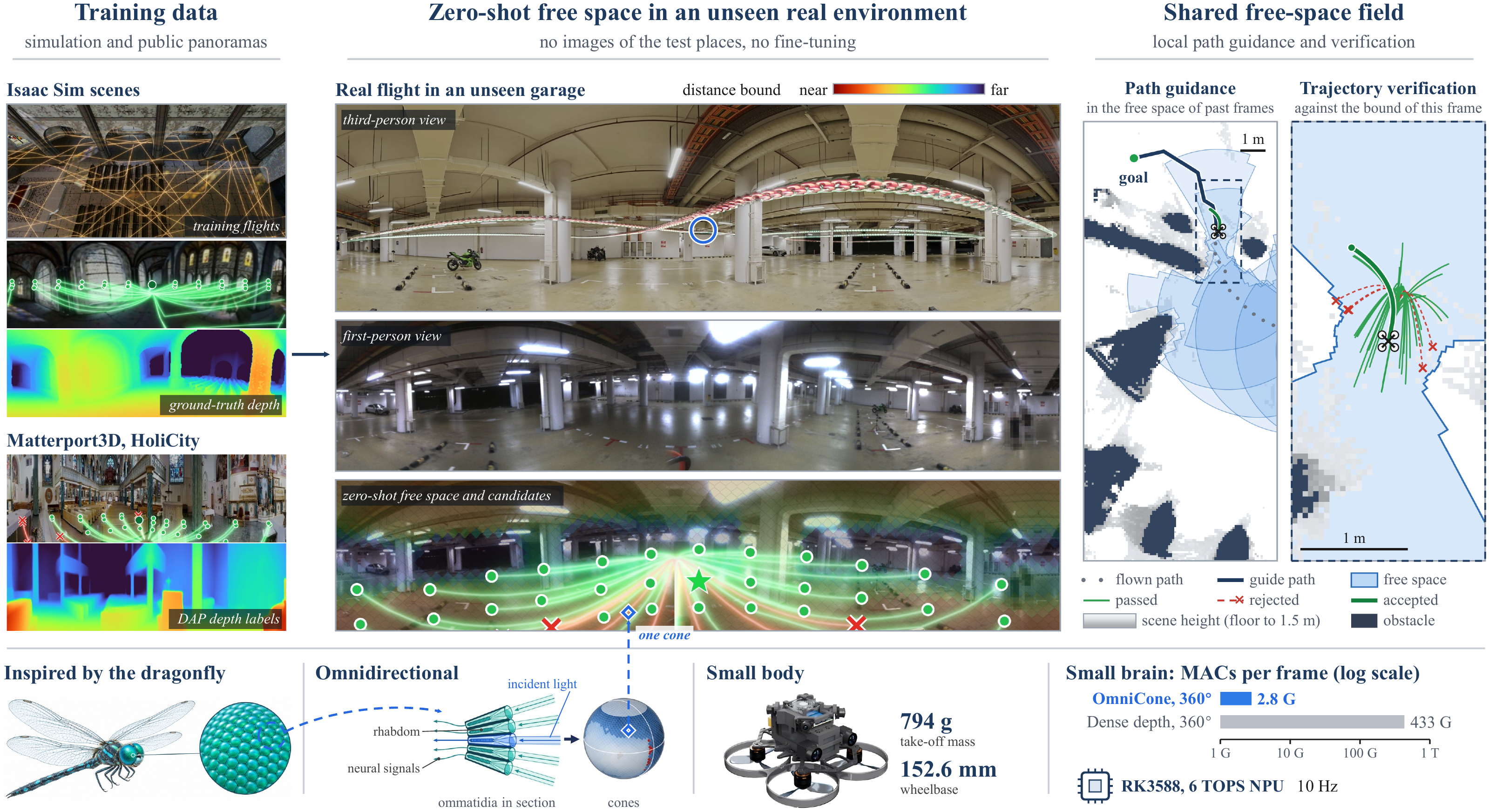}
  \caption{Inspired by the directional sampling of a dragonfly's compound eye (bottom), OmniCone encodes a $360^\circ$ panorama with one free-distance bound per cone. Blue diamonds mark the same cone on the sphere and in the onboard view. Trained on simulated scenes and public panoramas (left), OmniCone guides a 794\,g quadrotor through an unseen garage (center). The planner fuses recent fields for path guidance and checks each candidate's swept volume against the bounds in individual frames (right). Green circles mark verified endpoints, red crosses mark rejections, and the star marks the selected stop. On a single RK3588, OmniCone runs at 10\,Hz. Processing four fisheye views costs 2.8\,GMAC per frame, compared with 433\,GMAC for Depth Anything~V2 Small.}
  \label{fig:concept}
\end{figure*}

A quadrotor can change its direction of flight independently of its heading. This agility calls for free-space perception across the full azimuth. A small airframe limits the sensing payload, and perception shares the onboard processor with visual--inertial odometry and flight control~\cite{palossi2019nano,huang2025towards}. How much geometry must the vehicle perceive to fly safely in any direction?

Depth images and local maps provide spatial constraints that planners can reuse across candidate motions~\cite{bucki2020rappids,zhou2022swarm,musil2025monospheres}. OmniNxt~\cite{liu2024omninxt} builds such a map from panoramic stereo. The cost of dense depth estimation grows with coverage. Even for a single forward view, a small monocular depth model in our benchmark requires 121.5\,GMAC (Appendix~\ref{app:bench}). Moreover, a surface occupying few pixels can determine the clearance of an entire maneuver while contributing little to mean depth error. Learned planners can generate and score trajectories directly from image features~\cite{loquercio2021learning,lu2025yopov2,shen2026stereo}, typically from a forward view. These scores rank the proposals but leave the planner without explicit geometry to check clearance through braking or evaluate a different motion.

The key observation behind OmniCone is that the scene determines how far free space extends in each direction, while each maneuver determines how much of that space the vehicle needs. Our representation draws on the directional sampling of a dragonfly's compound eye (Fig.~\ref{fig:concept}). Each ommatidium samples a narrow range of directions~\cite{olberg2012visual}, and descending neurons relay a compact directional signal to the wing motor centers~\cite{gonzalez2013eight}. OmniCone partitions the panorama from four fisheye cameras into angular cones. All candidate motions share a single field of free-distance bounds, one per cone. A motion fits within the field precisely when the radial extent of its swept volume in every intersected cone lies within that cone's bound.

The field must retain enough detail to distinguish free from obstructed directions. We separate the visibility constraint inherent in a radial field from the additional clearance required by finite angular and radial resolution. This yields a resolution criterion based on the clearance of the segments joining the origin to the swept volume. To learn the field, OmniCone pools obstacle evidence across angular scales and predicts the probability that each cone remains free up to each of 27 distances. A motion that clears the labeled obstacles can still exceed the predicted bounds. We penalize this excess during training and verify each proposed replacement against recent fields, preserving a stopping option at every update.

Dense depth provides supervision for learning this compact geometry. A panoramic depth foundation model labels public panoramas offline, complementing the exact geometry available in simulation. On board, a single encoder supplies features for free-space prediction and trajectory generation. We deploy the network at unseen sites without fine-tuning. Our sensor head integrates four fisheye cameras, an IMU, and a single RK3588 processor. We use it for flight and to record each site for Gaussian-splatting reconstruction~\cite{kerbl2023gaussian}. Each digital twin renders the vehicle's camera views along the trajectory chosen by each planner, enabling repeatable closed-loop comparisons.

Our contributions are as follows.
\begin{enumerate}
  \item \emph{Containment and resolution in a compact free-space field.} We prove that a radial field contains a swept volume if and only if, in every intersected cone, the free distance exceeds the volume's maximum radial extent (Theorem~\ref{thm:main}). We bound the additional clearance required by finite angular and radial resolution in terms of cone width, radial spacing, and trajectory range (Proposition~\ref{prop:resolution}). For uncertain distances, the per-cone survival probabilities bound the probability of containment for any dependence among cones (Theorem~\ref{thm:risk}).
  \item \emph{Zero-shot panoramic free-space perception.} A cone head pools obstacle evidence across angular scales and predicts the survival probability of free space at geometrically spaced distances in each cone. The trajectory head shares the same panoramic encoder, using 2.8\,GMAC per frame in total, and is trained with a verification-aware loss that penalizes the amount by which each candidate's radial requirements exceed the predicted bounds. The network is trained only on simulated scenes and public panoramas and is deployed without fine-tuning on the test scenes.
  \item \emph{Navigation on the shared field.} We estimate travel times along alternative routes from the braking distance available in the fused field. Each proposed trajectory is verified directly against the nonconvex free region of the current field. Every accepted trajectory ends at rest. If each accepted trajectory keeps the required clearance until rest, the vehicle keeps its clearance even if all subsequent replanning attempts fail (Corollary~\ref{cor:exec}).
  \item \emph{Embedded system and real-scene evaluation.} A compact sensor head integrates four synchronized fisheye cameras, an IMU, and a single RK3588 processor~\cite{rockchip2021rk3588}, which runs OmniCone at 10\,Hz alongside visual--inertial odometry and flight control. Using recordings from the same head, we reconstruct eight digital twins across five sites; in them, OmniCone reached the goal without collision in 95.0\,\% of 160 closed-loop tasks, compared with 80.0\,\% for the best of seven baselines. In real flights in a parking garage and building passages unseen during training, the quadrotor flew at up to 3.1\,m/s.
\end{enumerate}

\section{Related Work}
\label{sec:related}

\begin{table*}[t]
\centering\scriptsize\setlength{\tabcolsep}{2pt}
\caption{Comparison of representative visual navigation systems and geometry-based planning methods.}
\label{tab:position}
\begin{tabular*}{\textwidth}{@{\extracolsep{\fill}}llllllll@{}}
\toprule
Method & Visual input & Geometry & Memory / guidance & Motion selection & Training data & Platform & TOPS \\
\midrule
RAPPIDS~\cite{bucki2020rappids} & Depth & Free-space pyramids & -- & Motion primitive checking & -- & -- & -- \\
EGO-Planner v2~\cite{zhou2022swarm} & Depth & Local occupancy map & Map-based navigation & Trajectory optimization & -- & -- & -- \\
Loquercio et al.~\cite{loquercio2021learning} & Stereo depth & Implicit features & -- & Learned trajectory scoring & Simulation & Jetson TX2 & 1.3$^\ast$ \\
YOPOv2~\cite{lu2025yopov2} & RGB-D & Implicit features & -- & Learned primitive scoring & Simulation & Orin NX & 70--100 \\
Stereo-Planner~\cite{shen2026stereo} & Stereo RGB & Implicit features & -- & Learned trajectory scoring & Simulation & Orin NX & 70--100 \\
OmniNxt~\cite{liu2024omninxt} & Four fisheye & Panoramic stereo depth & Map-based guidance & Trajectory optimization & -- & Orin NX & 100 \\
MonoSpheres~\cite{musil2025monospheres} & Monocular RGB & Free-space spheres & Sphere map & Geometry-based planning & -- & -- & -- \\
PwC~\cite{dixit2024perceive,mei2026perceive} & RGB-D & Calibrated 3-D boxes & Obstacle map & Sampling-based planning & Pretrained model & Orin NX & 100 \\
\midrule
\textbf{OmniCone (ours)} & Four fisheye + IMU & Ordinal directional free space & Fused travel-time guidance & Learned, verified trajectories & Simulation, panoramas & \textbf{RK3588} & \textbf{6} \\
\bottomrule
\multicolumn{8}{@{}l@{}}{``--: not reported or not learned. TOPS: vendor peak AI throughput, not directly comparable across precisions and architectures. $^\ast$TFLOPS (FP16).}
\end{tabular*}
\end{table*}

Table~\ref{tab:position} compares the geometry available to each planner and its role in navigation.

\subsection{Planning on explicit geometry}

Local occupancy maps let planners reuse depth observations for path search and trajectory optimization~\cite{zhou2021ego,zhou2022swarm}. OmniNxt~\cite{liu2024omninxt} builds a volumetric map from panoramic stereo, whereas RAPPIDS~\cite{bucki2020rappids} checks motion primitives against free-space pyramids constructed directly from a depth image. Both rely on dense depth estimates whose cost increases with angular coverage. MonoSpheres~\cite{musil2025monospheres} constructs free-space spheres from sparse monocular SLAM observations and accounts for map uncertainty. Given a map, safe flight corridors~\cite{liu2017planning,wang2024firi} impose convex spatial constraints on trajectory optimization~\cite{wang2022gcopter}, and RAPTOR~\cite{zhou2021raptor} guides optimization along topologically distinct paths.

A single convex corridor can exclude feasible routes around an obstacle. Direct containment checks can evaluate these alternatives in a shared nonconvex field, which also provides braking distances for estimating travel times. Field design reverses the containment problem. Given a trajectory with known clearance, what resolution preserves it? In a radial field, clearance must extend along the segments from the origin to the swept volume. Section~\ref{sec:certify} derives a resolution criterion from the clearance of this radial hull.

\subsection{Learned motion selection}

Learned planners score candidate motions~\cite{loquercio2021learning,lu2025yopov2}, and Stereo-Planner~\cite{shen2026stereo} generates trajectories by querying latent stereo features. Related approaches embed optimization in flight networks~\cite{han2024learning} or learn corridors for driving~\cite{zhang2025drive}. A learned score can rank motions efficiently, but even the highest-ranked proposal may lack the clearance to stop. FASTER~\cite{tordesillas2022faster} maintains a stopping option in known free space. We apply this principle~\cite{ren2025safety} by separating ranking from acceptance. A proposal can replace the active stopping trajectory only after it passes geometric verification.

\subsection{Learning geometry for verification}

Monocular depth models transfer across visual domains~\cite{yang2024depthv2,piccinelli2025unidepthv2,piccinelli2025unik3d}. ZipDepth~\cite{tosi2026zipdepth} reduces inference cost, and visual--inertial landmarks can recover metric scale~\cite{yang2025zeroshot}. We use two panoramic depth models. EG360~\cite{ding2026eg360} provides the onboard feature encoder, while Depth Any Panoramas (DAP)~\cite{lin2025dap} supplies offline depth labels for Matterport3D~\cite{chang2017matterport3d} and HoliCity~\cite{zhou2020holicity}.

Ordinal depth regression~\cite{fu2018deep} and pixelwise uncertainty estimation~\cite{kendall2017uncertainties} characterize individual rays. Verification requires every ray in a cone to remain free to the queried distance. A prediction error changes this decision when the bound crosses the required distance. A generator trained on labeled geometry alone can therefore propose motions the predicted field rejects. Our verification-aware loss penalizes the excess over the predicted bound.

Probabilistic planning~\cite{polevoy2026rlguided}, calibrated obstacle predictions~\cite{dixit2024perceive,mei2026perceive}, and conformal risk control~\cite{angelopoulos2024conformal} address uncertainty in navigation. One obstacle can affect several cones. Section~\ref{sec:prob} bounds the probability of any shortfall under arbitrary dependence using the marginal probabilities at the required distances.

\subsection{Transfer and embedded evaluation}

Palossi et al.~\cite{palossi2019nano} demonstrated onboard visual navigation on a nano-drone. OmniNxt~\cite{liu2024omninxt} integrates four fisheye cameras with odometry and mapping. As these processes compete for onboard resources~\cite{huang2025towards}, we measure the planning rate in flight with sensing, estimation, and control running concurrently.

Simulation-trained planners have transferred to real aircraft~\cite{loquercio2021learning,lu2025yopov2,shen2026stereo}. Closed-loop comparisons require a fixed scene and task while each planner controls its own observations. Gaussian splatting~\cite{kerbl2023gaussian} supports novel views from distorted cameras~\cite{wu2025gut}. SOUS VIDE~\cite{low2024sousvide} uses reconstructed scenes to train a flight policy. We reserve our reconstructions for evaluation, keeping all test sites unseen during training.

\section{Problem Statement and Overview}
\label{sec:overview}

\begin{figure*}[t]
  \centering
  \includegraphics[width=\textwidth]{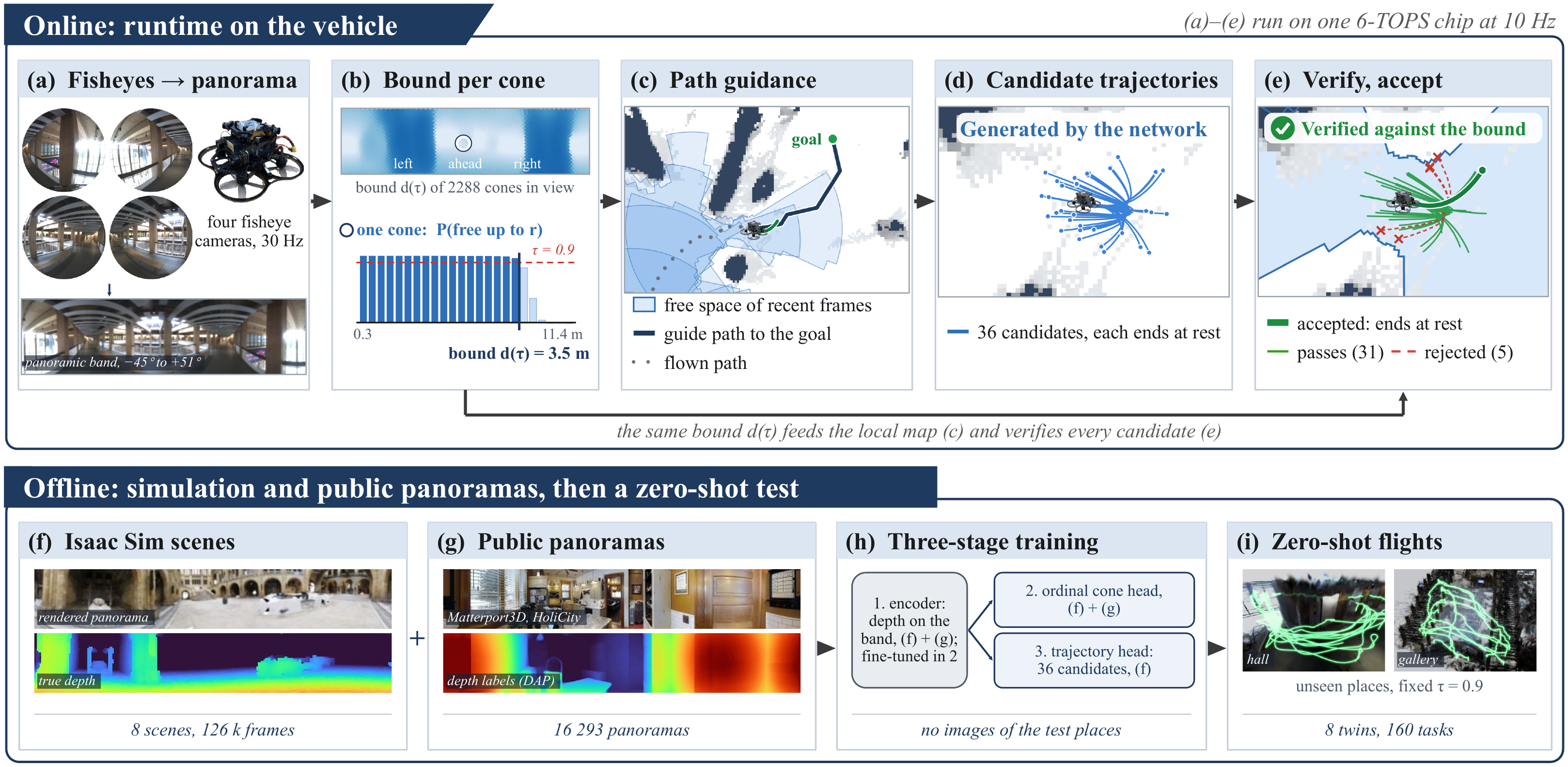}
  \caption{OmniCone overview. (a)--(e) Onboard planning uses recent free-space fields for guidance and the current and two preceding fields for verification. (f)--(i) We train on simulated scenes and public panoramas and test in unseen digital twins.}
  \label{fig:system}
\end{figure*}

\subsection{Problem statement}
\label{sec:problem}

\emph{Vehicle and scene.} A quadrotor navigates using onboard computation, panoramic cameras, and an inertial measurement unit (IMU). Let $g$ denote the local goal direction. We model the vehicle as a ball of radius $r_v$ centered at $x(t)$ and static obstacles as a closed set $O\subset\mathbb{R}^3$. Collision avoidance requires $\operatorname{dist}(x(t),O)\ge r_v$ at all times. We reserve an allowance $\rho$ for the combined tracking and state-estimation error.

\emph{Directional geometry.} We incorporate part of the required clearance into the shared field by inflating $O$ with a closed ball $B_m$ of radius $m$. In the body frame at image capture, closed cells that partition the unit sphere extend radially into cones $\mathcal{C}_j$ with shared boundaries. The nearest inflated obstacle in cone $j$, or the horizon $\ell$ if it is closer, sets the free distance
\begin{equation}
d_j^\star=\min\bigl\{\ell,\ \inf\{|y|:\ y\in(O\oplus B_m)\cap\mathcal{C}_j\}\bigr\},
\label{eq:dstar}
\end{equation}
where $\inf\emptyset=\infty$. From the current images, the network predicts the probability $\hat S_j(s)$ that cone $j$ is free up to distance $s$. Thresholding at $\tau\in(0,1)$ yields a bound $d_j(\tau)$ that is nonincreasing in $\tau$ (Section~\ref{sec:field-cones}). Training labels $d_j^{\rm lab}$, capped at $\ell$ in the same way, come from simulated geometry and from depth predictions on public panoramas (Section~\ref{sec:data-train}). Evaluation labels come from the reconstructed geometry of the twins. Since overestimation can conceal a clearance violation, we reserve an allowance $\Delta_{\rm lab}$ for one-sided label error and assume $d_j^{\rm lab}\le d_j^\star+\Delta_{\rm lab}$ in the analysis.

\emph{Planning and execution.} To allow braking between updates, each candidate $\pi$ is a \emph{stopping trajectory} that reaches zero velocity, acceleration, and jerk and remains at rest. The last accepted candidate is the active reference $x_{\rm ref}(t)$. The vehicle follows it to rest unless a verified candidate replaces it (Section~\ref{sec:recursive}). An accepted trajectory is \emph{unsafe} if its clearance from $O$ falls below $r_v+\rho$ anywhere, including on a segment later replaced. A flight is \emph{unsafe} if it accepts at least one unsafe trajectory.

\subsection{Overview}
\label{sec:pipeline}

Fusing fields preserves routes visible from earlier poses, but voting across frames can suppress a recent obstacle observation. OmniCone therefore uses the fused map for guidance and individual fields for verification (Fig.~\ref{fig:system}). The network proposes and ranks stops toward the local goal. The planner accepts the first candidate that passes the dynamic and geometric checks.

\section{Geometry and Resolution of Trajectory Verification}
\label{sec:certify}

\begin{figure*}[t]
  \centering
  \includegraphics[width=\textwidth]{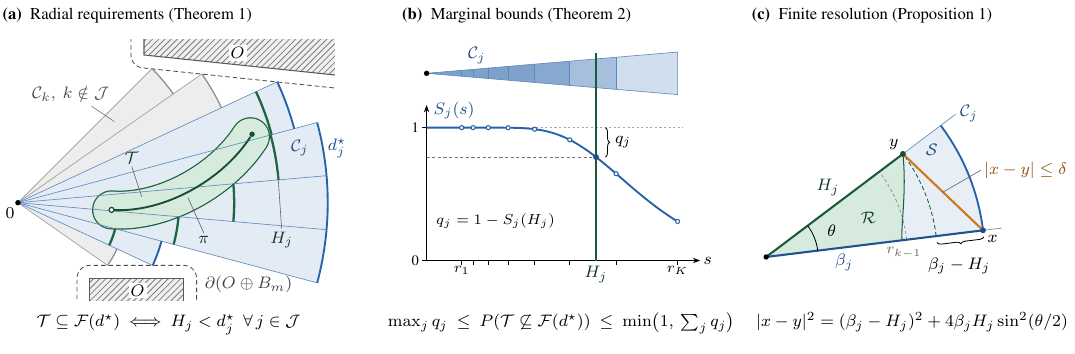}
  \caption{Trajectory verification. (a) The farthest point of the swept volume in each intersected cone sets the required distance. The dashed line marks the obstacle margin. (b) Per-cone probabilities bound the risk of any shortfall. (c) Cone width and radial rounding enlarge the radial hull.}
  \label{fig:certify}
\end{figure*}

Angular aggregation can obscure free directions within a cone. Refinement can recover these directions, but a radial field still ends at the first obstacle on each ray. We distinguish these effects by characterizing the space required to contain a motion (Fig.~\ref{fig:certify}). Proofs not given here appear in Appendix~\ref{app:proofs}.

\subsection{One radial requirement per intersected cone}
\label{sec:what}\label{sec:field-safety}\label{sec:demand}

Clearance along the entire motion depends on the volume swept by the vehicle. A ball of radius $r$ following $\pi$ sweeps out a compact set $\mathcal{T}$ in the field frame, since $\pi$ reaches rest in finite time. Let $\mathcal{J}$ index the cones that intersect $\mathcal{T}$. All points in a cone share one range limit, so the farthest sets the \emph{radial requirement}
\begin{equation}
H_j=\max\{|x|:x\in\mathcal{T}\cap\mathcal{C}_j\},\quad j\in\mathcal{J}.
\label{eq:demand}
\end{equation}
A vector of free distances $d$ defines the radial free region
\[
\mathcal{F}(d)=\{x:|x|<d_j\text{ for every }j\text{ whose cone contains }x\}.
\]
A point on a shared boundary must satisfy the bounds of all incident cones. A set passes the \emph{containment test} in the predicted field if its radial requirements satisfy $H_j\le d_j(\tau)+\mathrm{tol}$ in every cone it intersects, where $\mathrm{tol}$ is a numerical tolerance.\label{def:contain}

\begin{theorem}[Radial requirements and clearance]\label{thm:main}\label{thm:recursive}\label{thm:local}\label{prop:dominance}
\emph{(a) True geometry.} Containment in the true field holds exactly when each intersected cone meets its requirement,
\[
\mathcal{T}\subseteq\mathcal{F}(d^\star)
\quad\Longleftrightarrow\quad
H_j<d_j^\star\quad\forall j\in\mathcal{J}.
\]
Under either condition, the trajectory keeps a clearance above $m+r$ from $O$.

\emph{(b) Label error.} Assume $d_j^{\rm lab}\le d_j^\star+\Delta_{\rm lab}$ and $\Delta_{\rm lab}+\mathrm{tol}<\min\{m,r\}$. If $H_j\le d_j^{\rm lab}+\mathrm{tol}$ in every intersected cone, then the clearance of the trajectory from $O$ is at least
\begin{equation}
c=m+r-\Delta_{\rm lab}-\mathrm{tol}.
\label{eq:budget}
\end{equation}
Consequently, if a trajectory passes the containment test with clearance below $c$, some intersected cone satisfies both $H_j-\mathrm{tol}>d_j^{\rm lab}$ and $d_j(\tau)>d_j^{\rm lab}$.
\end{theorem}

In part~(a), the farthest point in each cone determines whether the swept volume fits within its bound, and all candidates share the same bounds. In part~(b), moving each swept-volume point toward the origin by $\Delta_{\rm lab}+\mathrm{tol}$ returns it to the true free region, which reduces the clearance by at most this amount. Every clearance violation therefore traces to an intersected cone whose predicted bound exceeds its label.

\subsection{Cost of finite resolution}
\label{sec:corridor-event}

A radial field with positive bounds that contains the swept volume also contains every segment joining it to the origin. Their union, the \emph{radial hull} $\mathcal{R}$, can intersect obstacles that the motion clears. Let $\theta$ be the largest angular diameter of a cone, and let $\beta_j\ge H_j$ be the requirement rounded up to a radial grid that starts at zero and ends at $\ell$. The \emph{discrete envelope}
\begin{equation}
\mathcal{S}=\bigcup_{j\in\mathcal{J}}\{x\in\mathcal{C}_j:|x|\le\beta_j\}
\label{eq:hull}
\end{equation}
extends each rounded requirement to all directions in its cone.

\begin{proposition}[Angular--radial discretization]\label{prop:resolution}
If $H_j\le\ell$ for all $j\in\mathcal{J}$, then
$\mathcal{R}\subseteq\mathcal{S}\subseteq\mathcal{R}\oplus B_\delta$, where
\begin{equation}
\delta=\max_{j\in\mathcal{J}}
\sqrt{(\beta_j-H_j)^2+4\beta_jH_j\sin^2(\theta/2)}.
\label{eq:disc-delta}
\end{equation}
Thus $\operatorname{dist}(\mathcal{R},O\oplus B_m)>\delta$ ensures that $\mathcal{S}$ avoids the inflated obstacles. Angular refinement on a fixed radial grid cannot enlarge $\mathcal{S}$. Each child cone has a true free distance at least as large as its parent's.
\end{proposition}

Rounding extends the range in cone $j$ by $\beta_j-H_j$, and two directions in one cone differ by at most $\theta$. Every point of the envelope therefore lies within $\delta$ of the radial hull.

\emph{Choosing the resolution.} Let consecutive positive grid levels have ratio $\gamma$. For requirements between the first and last positive levels, $\beta_j\le\gamma H_j$, and the envelope avoids the inflated obstacles if every $j\in\mathcal{J}$ satisfies
\begin{equation}
H_j\sqrt{(\gamma-1)^2+4\gamma\sin^2(\theta/2)}<\operatorname{dist}(\mathcal{R},O\oplus B_m).
\label{eq:resolution-budget}
\end{equation}
Longer requirements thus demand finer resolution at fixed clearance. The angular part alone is $2H_j\sin(\theta/2)$, a fixed fraction of $H_j$. Appendix~\ref{sec:exp-res} evaluates angular resolution with true free distances.

\subsection{Uncertainty at the required distances}
\label{sec:prob}

The selected motion fixes the range required in each cone. By Theorem~\ref{thm:main}(a), containment fails exactly when some intersected cone falls short of its requirement. A shortfall in cone $j$ has probability
\begin{equation}
q_j=P(d_j^\star\le H_j),
\label{eq:true-survival}
\end{equation}
conditioned, like all probabilities in this section, on the observations used to select the motion. One obstacle can affect several cones, so we allow any dependence among them.

\begin{theorem}[Marginal bounds for containment]\label{thm:risk}\label{prop:risk}
For any dependence structure among the cone distances,
\begin{equation}
\max_{j\in\mathcal{J}}q_j\le P\bigl(\mathcal{T}\not\subseteq\mathcal{F}(d^\star)\bigr)\le
\min\Big\{1,\sum_{j\in\mathcal{J}}q_j\Big\}.
\label{eq:risk}
\end{equation}
\end{theorem}

These Boole--Fr\'echet bounds are tight for the given marginals~\cite{frechet1951tableaux}. When $d_j^\star$ is continuously distributed below the horizon, one survival curve per cone, $S_j(s)=P(d_j^\star\ge s)$, gives $q_j=1-S_j(H_j)$ for every candidate with $H_j<\ell$. If each $q_j\le1-\tau$, containment fails with probability at most $1-\tau$ times the number of intersected cones. A survival curve for each cone therefore suffices to bound the risk of any candidate, without modeling the dependence among cones. Section~\ref{sec:method} learns these curves.

\subsection{Continuous checks and stopping execution}
\label{sec:exec}

To cover motion between samples, we enlarge each sample ball by a bound on the distance to the nearest sample.
\begin{lemma}[Sample coverage]\label{lem:sample}
Suppose each trajectory point lies within $\Delta s/2$ of a sample. If the ball of radius $r+\Delta s/2$ around every sample passes the containment test, the entire swept volume passes.
\end{lemma}

If later updates fail, the vehicle follows the active reference to rest. Every reference must therefore keep the clearance
\begin{equation}
\operatorname{dist}(\pi(t),O)\ge r_v+\rho\quad\text{for all }t.
\label{eq:event}
\end{equation}
Under the assumptions of Theorem~\ref{thm:main}(b), a passing trajectory satisfies~\eqref{eq:event} if $c\ge r_v+\rho$ and no predicted bound in an intersected cone exceeds its label. The following corollary connects this condition to the stopping rule~\cite{tordesillas2022faster,ren2025safety}.
\begin{corollary}[Conditional stopping fallback]\label{cor:exec}
Assume a static scene, an initial reference that satisfies~\eqref{eq:event}, and $|x(t)-x_{\rm ref}(t)|\le\rho$ throughout execution, including at rest. If every accepted reference satisfies~\eqref{eq:event} and the vehicle follows it to rest unless a new reference replaces it, then $\operatorname{dist}(x(t),O)\ge r_v$ even if all subsequent replanning attempts fail.
\end{corollary}
\begin{proof}
The stopping rule always keeps an active reference, so the 1-Lipschitz property of distance gives $\operatorname{dist}(x(t),O)\ge\operatorname{dist}(x_{\rm ref}(t),O)-\rho\ge r_v$.
\end{proof}

\emph{Onboard verification.}\label{app:verif} A sample ball that contains the origin intersects every cone. The verifier therefore limits the sample radius to a fixed fraction of the distance to the origin, which lowers the clearance bound there by the reduction in radius. It represents each cone in the camera band by a circular cap. Section~\ref{sec:exp-bench} checks each accepted trajectory against the reference geometry over its entire duration.

\section{Zero-Shot Panoramic Free-Space Perception}
\label{sec:field}\label{sec:method}

\begin{figure*}[t]
  \centering
  \includegraphics[width=\textwidth]{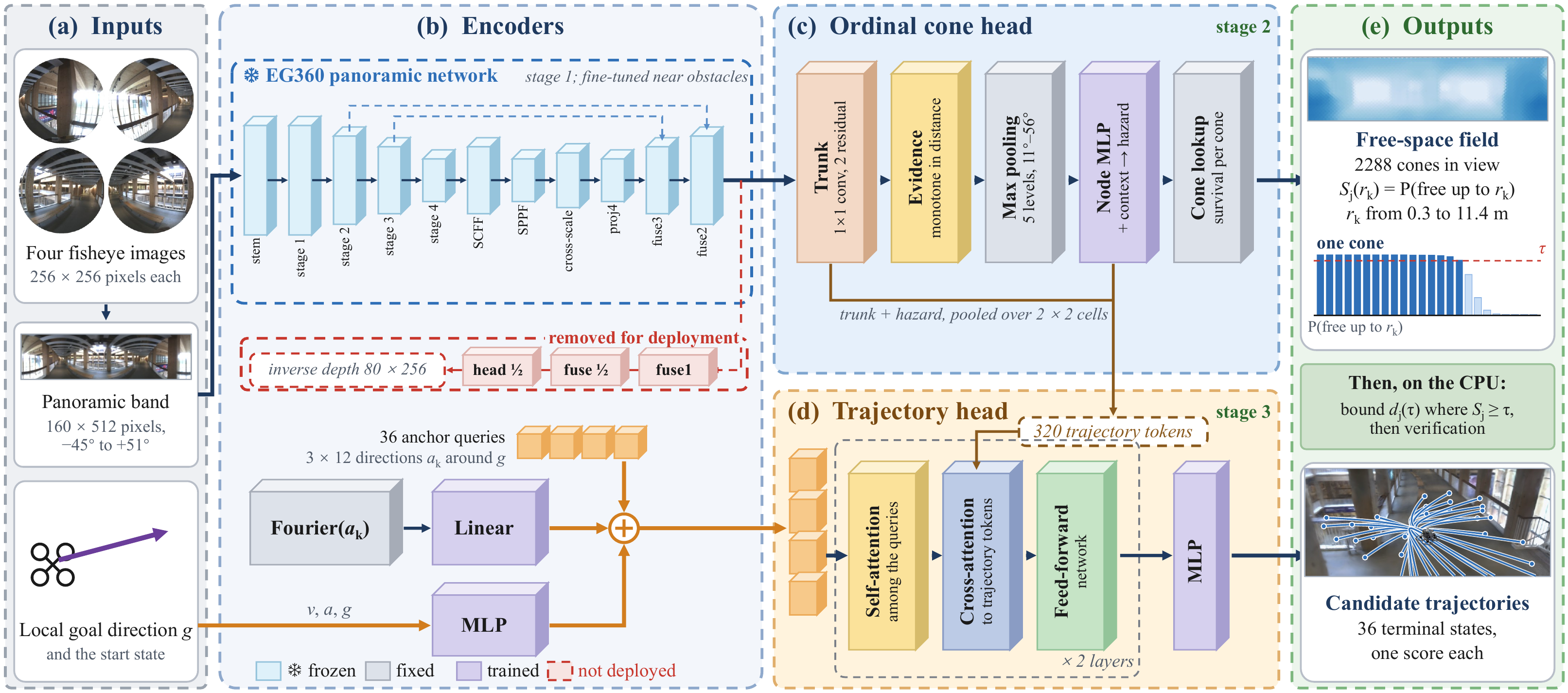}
  \caption{OmniCone architecture. (a)--(d) The cone and trajectory heads share a panoramic encoder. The depth branch (red) is used only during training. (e) The CPU derives free-distance bounds from survival probabilities and verifies candidate trajectories.}
  \label{fig:net}
\end{figure*}

\begin{figure*}[t]
  \centering
  \includegraphics[width=\textwidth]{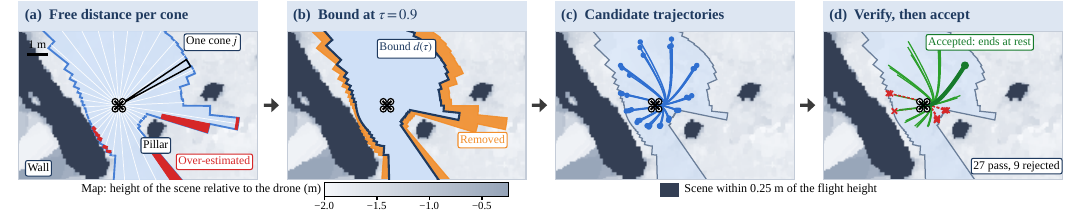}
  \caption{Trajectory selection in a digital twin. (a)--(b) Thresholding at $\tau=0.9$ removes the orange regions, including the free-space overestimates in red. (c)--(d) Crosses mark rejected trajectories. The thick green curve marks the selected trajectory.}
  \label{fig:field}
\end{figure*}

The range queried in~\eqref{eq:true-survival} depends on the maneuver. We therefore estimate a goal-independent survival curve for each cone in one forward pass (Fig.~\ref{fig:net}, Remark~\ref{rem:survival}). Table~\ref{tab:params} and Appendix~\ref{app:impl-details} give implementation details.

\subsection{Panoramic free-space field}
\label{sec:field-cones}\label{sec:field-bound}\label{sec:efficiency}\label{sec:odometry}\label{sec:software}\label{sec:active}

Assigning each direction to the nearest HEALPix center~\cite{gorski2005healpix} partitions the sphere into cones of nearly equal solid angle. We resample four fisheye views into an elevation band (Fig.~\ref{fig:net}(a)). The airframe obstructs the view below this band. Prediction and verification use only the cones within the band (Table~\ref{tab:params}).

Free space up to $r_k$ implies free space at every shorter range. To preserve this ordering on $0=r_0<r_1<\cdots<r_K=\ell$, the ordinal head~\cite{fu2018deep} predicts hazards $h_{j,k}\in[0,1]$. Each hazard is the probability that the first inflated obstacle lies in the interval $[r_{k-1},r_k)$, given that all earlier intervals are free. Survival through level $k$ is
\begin{equation}
\hat S_j(r_k)=\prod_{l\le k}(1-h_{j,l}).
\label{eq:survival}
\end{equation}
This product can represent any nonincreasing survival sequence, and geometric spacing of the levels bounds the relative rounding error in~\eqref{eq:resolution-budget}. Interpolation between the levels extends $\hat S_j$ continuously to every range $s\in[0,\ell]$ (Appendix~\ref{app:impl-details}).

At a fixed threshold $\tau$, a single inversion of each curve supplies the bound for all candidates,
\begin{equation}
d_j(\tau)=\sup\{s\in[0,\ell]:\ \hat S_j(s)\ge\tau\}.
\label{eq:ord-bound}
\end{equation}
By continuity and monotonicity, $H_j\le d_j(\tau)$ if and only if $\hat S_j(H_j)\ge\tau$ for $H_j\le\ell$. Each query thus reduces to a comparison with the predicted lower $(1-\tau)$-quantile.

Increasing $\tau$ yields nested free regions (Fig.~\ref{fig:field}(a)--(b)). A tighter bound can exclude a fast maneuver that requires a long braking distance while retaining a slower stop.

Verification requires the distance to the nearest inflated obstacle in each cone. A depth loss averages over pixels, whereas a few pixels can set this distance. The cone head is trained directly on this distance and predicts its distribution, so a lower quantile serves as the bound.

\begin{remark}[Survival function or point estimate]\label{rem:survival}
The required range varies with the candidate (Theorem~\ref{thm:main}). Direct quantile regression gives a bound at a chosen probability level. A survival curve supports both the range queries in Theorem~\ref{thm:risk} and a variable $\tau$ (Section~\ref{sec:exp-ablation}).
\end{remark}

\subsection{Network and three-stage training}
\label{sec:field-input}

A small image region can determine the free distance of an entire cone. Stage~1 learns to localize surfaces, stage~2 aggregates obstacle evidence across directions, and stage~3 trains the trajectory head on the resulting bounds. Training excludes all evaluation sites.

\emph{Stage 1. Panoramic depth.} Dense depth supervises every visible surface, including those that do not set a cone's minimum. We adapt the EG360 encoder--decoder~\cite{ding2026eg360}, designed for full spherical panoramas, to our elevation band. Starting from the published weights, we train it on simulated images and public panoramas with an $L_1$ inverse-depth loss and a multiscale gradient term~\cite{ranftl2022midas}. We discard the depth branch (red in Fig.~\ref{fig:net}(b)). Both heads reuse encoder features at one-eighth resolution.

\emph{Stage 2. Ordinal cone head (Fig.~\ref{fig:net}(c)).} A fixed inflation radius subtends a larger angle at shorter ranges. We therefore pool obstacle evidence over windows of several angular sizes. A convolutional trunk on the frozen encoder predicts evidence of an obstacle within $r_k$ at each cell of a grid over the band. This evidence is nondecreasing in $r_k$. Max pooling preserves strong responses from thin obstacles. A multilayer perceptron combines these maxima with contextual features to produce the hazards at the cone centers.

We train the head by minimizing the weighted negative log-likelihood of the labels~\cite{tutz2016modeling},
\begin{equation}
\begin{gathered}
L_{\rm cone}=-\frac{\sum_jw(d_j^{\rm lab})\log\hat P_j}{\sum_jw(d_j^{\rm lab})},\\
\hat P_j=\begin{cases}
\hat S_j(r_{k-1})\,h_{j,k}, & r_{k-1}\le d_j^{\rm lab}<r_k,\\
\hat S_j(\ell), & d_j^{\rm lab}=\ell,
\end{cases}
\end{gathered}
\label{eq:cone-loss}
\end{equation}
where $\hat P_j$ is the predicted probability of the interval that contains the label and the sums run over the cones in view. The second case covers cones that are free to the horizon. The weight $w$ decreases with the label distance to emphasize nearby obstacles. An auxiliary binary cross-entropy with depth-derived targets supervises the evidence grid.

\emph{Near-obstacle fine-tuning.} Expert flights rarely approach the surfaces that most constrain braking. The final epoch of stage~2 combines poses near obstacles (Section~\ref{sec:data-train}) with a subset of the expert frames and the public panoramas. During this epoch, we also update the encoder at a lower learning rate.

\emph{Stage 3. Trajectory head.} With the field network frozen, we train the trajectory head on the predicted bounds. Section~\ref{sec:proposals} presents its architecture and training objective.

\emph{What the cone head estimates.} Distance weighting favors shorter free distances. Condition all probabilities on the network input, and let $S^{\rm lab}_j(r_k)=P(d_j^{\rm lab}\ge r_k)$ be the survival function of the label.
\begin{proposition}[Conservative survival target]\label{prop:calib}
Let $w>0$ be nonincreasing in the label distance. Over all hazard sequences, the survival probabilities that minimize the expected weighted loss are, at each level $r_k$,
\begin{equation}
\tilde S_j(r_k)=S^{\rm lab}_j(r_k)\,
\frac{E[w\mid d_j^{\rm lab}\ge r_k]}{E[w]}
\le S^{\rm lab}_j(r_k).
\label{eq:calib}
\end{equation}
Equality holds for constant $w$.
\end{proposition}
The proof is in Appendix~\ref{app:calib}.
\begin{remark}[Meaning of the threshold]\label{rem:calib}
If $\tilde S_j(r_k)\ge\tau$, the label falls short of $r_k$ with probability at most $1-\tau$. This is the label counterpart of $q_j$ in Theorem~\ref{thm:risk}. Near-obstacle fine-tuning changes the input distribution but not the form of~\eqref{eq:calib}.
\end{remark}

\subsection{Training data}
\label{sec:data-train}\label{sec:data}

\begin{figure}[t]
  \centering
  \includegraphics[width=\columnwidth]{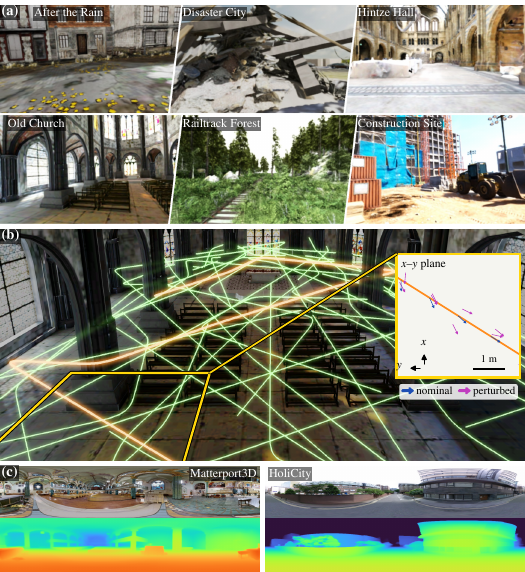}
  \caption{Training data. (a) Isaac Sim scenes. (b) Expert flights with nominal and perturbed camera poses (inset). (c) Public panoramas with DAP depth labels (red near, blue far).}
  \label{fig:tdata}
\end{figure}

\emph{Simulated scenes.} Eight Isaac Sim scenes, ranging from a construction site and a church to a forest and two warehouses, provide images with exact geometric labels (Fig.~\ref{fig:tdata}). Expert flights between random points follow paths that favor clearance. At each retained pose and at two perturbed copies of it, we render all four fisheye views and derive pixelwise depth and cone labels from the scene geometry. The dataset comprises 1500 flights and 125\,958 frames.

\emph{Near-obstacle states.} To cover close surfaces, we sample 22\,500 additional poses in six scenes, most within 1\,m of an obstacle, and render and label them as for the expert flights.

\emph{Public panoramas.} Matterport3D~\cite{chang2017matterport3d} (10\,359 indoor panoramas) and HoliCity~\cite{zhou2020holicity} (6\,253 outdoor city panoramas) diversify scene appearance. Depth predictions from DAP~\cite{lin2025dap} supply depth labels for stage~1 and cone labels within the band for stage~2. We train the trajectory head only in simulation because its losses require ground-truth free space.

\section{Navigation on the Shared Field}
\label{sec:nav}

\subsection{Local path guidance}
\label{sec:guide}

An overestimated free distance can create a spurious passage in the map. To let subsequent observations correct such errors, each field casts one vote per visible cell in a coarse 3-D grid in the odometry frame. Cells within $d_j(\tau)$ or the median range $d_j(0.5)$ receive a free vote. A short median range registers a hit immediately beyond it. Outside the flown path, a cell is \emph{blocked} if it has repeated hits that outnumber its free votes. Among the remaining cells, those within a recent bound are \emph{cleared}, those within an earlier bound or the median range are \emph{likely free}, and the rest are \emph{unknown}.

Limited braking distance can make a short route slower than a detour. To estimate travel time, we measure the contiguous range of cleared and likely free cells in each direction, discounting older observations. The admissible speed is the highest at which the vehicle can react and brake within this range, less a safety margin. The search assigns a low speed to unknown cells and favors the previous path to limit route changes. We place the local goal at a fixed lookahead along the path and reduce the lookahead if the direct segment is blocked.

\subsection{Learned trajectory generation}
\label{sec:proposals}

\emph{Stopping candidates.} Each candidate must join the active reference smoothly and end at rest. We define the \emph{switch} as the state of the active reference one planning latency ahead. At that state we match position, velocity, acceleration, and jerk. At the terminal position $p_f$ we require zero velocity, acceleration, and jerk. These eight constraints per axis determine a seventh-degree polynomial for each duration. A fixed rule selects the shortest duration satisfying the speed, acceleration, and jerk limits, leaving only $p_f$ to predict.

\emph{Trajectory head (Fig.~\ref{fig:net}(d)).} To represent distinct routes around obstacles (Remark~\ref{rem:anchor}), we adapt YOPOv2 anchors~\cite{lu2025yopov2} to a grid of azimuths and elevations around the local goal direction. Each query combines a Fourier encoding of the anchor direction with an embedding of the switch state and local goal direction in the anchor frame. The decoder lets the queries attend to one another and to pooled cone features, favoring those near each anchor. For each anchor, the head predicts the terminal position $p_f$ and a score estimating the cost of the resulting stop (Fig.~\ref{fig:net}(e)).

\emph{Problem per anchor.} Within the dynamic limits and the flight volume, each anchor should return the endpoint that solves
\begin{equation}
\min_{p_f}\ J(p_f)\quad\text{s.t.}\quad H_j\le d_j(\tau)+\mathrm{tol}\quad\forall j\in\mathcal{J},
\label{eq:anchor-problem}
\end{equation}
where the constraint is the containment test of the stop that ends at $p_f$ and $J$ combines the guidance and smoothness terms below. During training, we replace the constraint with a penalty $L_{\rm ver}$. The score estimates the penalized cost of the proposed stop and determines the order of verification.
\begin{remark}[Anchors as branches]\label{rem:anchor}
The feasible set in~\eqref{eq:anchor-problem} can have distinct branches around an obstacle. Regressing a single endpoint across branches can place it in the intervening obstacle. The guidance term encourages each anchor to explore a distinct branch. The head predicts endpoints for all anchors in one pass (Fig.~\ref{fig:field}(c)).
\end{remark}

\emph{Training objective.} Both labeled geometry and predicted bounds supervise each anchor (Remark~\ref{rem:errors}). We sample switch states and local goals for each frame and evaluate the geometric costs at $Q$ sample positions $p_k$ along each stop in the field frame.
\begin{itemize}
\item \emph{Label safety.} We place a point on each cone axis at the labeled obstacle distance. A penalty that decays exponentially with the distance from $p_k$ to the nearest such point keeps the stop away from obstacles.
\item \emph{Verification-aware loss.} Retrying a proposal at shorter ranges preserves its rank (Section~\ref{sec:verify}). A proposal can thus retain priority even when verification removes most of its predicted progress. To align the proposed range with the space available for execution, we compare the radial extent of each sample ball with $\tilde d(p_k)$, an angularly weighted soft minimum of the predicted bounds (Appendix~\ref{app:impl-details}). We penalize the excess,
\begin{equation}
L_{\rm ver}=\frac1Q\sum_{k=1}^Q\bigl[\,|p_k|+r+\mathrm{tol}-\tilde d(p_k)\,\bigr]_+,
\label{eq:ver-loss}
\end{equation}
where $[\cdot]_+$ is a smooth approximation of $\max\{0,\cdot\}$. A direct lookup of the bound has zero angular gradient inside a cone; the soft minimum lets a short bound in a neighboring cone push the proposal away before a sample crosses into that cone.
\item \emph{Guidance.} To maintain distinct alternatives, we draw each endpoint toward the goal range along its anchor and penalize lateral deviation from that direction.
\item \emph{Smoothness.} We penalize abrupt maneuvers by integrating squared acceleration and jerk over the trajectory.
\end{itemize}
\begin{remark}[Two errors of the field]\label{rem:errors}
The geometric terms address complementary prediction errors. When the field overestimates free space, the label cost penalizes stops that approach obstacles too closely (Theorem~\ref{thm:main}(b)). When the field underestimates free space, $L_{\rm ver}$ encourages proposals that the verifier can accept at their intended range.
\end{remark}

To compare stops on different bearings, we measure progress toward a common goal. The score head regresses a detached target that combines $L_{\rm ver}$ and smoothness with progress and lateral deviation relative to the local goal. A brief violation in one cone can contribute little to the average penalty $L_{\rm ver}$. The verifier therefore checks the maximum radial requirement~\eqref{eq:demand} of each cone instead of an average.

\subsection{Geometric verification and acceptance}
\label{sec:recursive}\label{sec:verify}

A single convex region can exclude feasible stops on different sides of an obstacle (Remark~\ref{rem:anchor}). We therefore test candidates directly in the nonconvex field (Algorithm~\ref{alg:verify}, Fig.~\ref{fig:field}(d)). If a candidate fails the dynamic or current-field check, we retry it at successively shorter ranges while preserving its rank and switch state.

\begin{algorithm}[t]
\caption{Verification and acceptance}
\label{alg:verify}
\begin{algorithmic}[1]
\Require proposed endpoints with predicted costs; switch state at $p_0$; bounds $d(\tau)$ of the current and preceding fields
\For{each proposal in order of increasing cost}
  \State $p\gets$ its endpoint, clipped to the flight volume
  \While{$p$ is beyond the minimum range from $p_0$}
    \State $\pi\gets$ stop from the switch state to $p$
    \If{$\pi$ is feasible and passes in the current field}
      \If{$\pi$ passes in all preceding fields}
        \State \Return $\pi$ \Comment{new active reference}
      \EndIf
      \State \textbf{break} \Comment{next proposal}
    \EndIf
    \State move $p$ toward $p_0$ \Comment{shorter range}
  \EndWhile
\EndFor
\State keep the active reference and follow it to rest
\end{algorithmic}
\end{algorithm}

\emph{Checks.} Bernstein control points bound the speed on each interval. Differential flatness gives tilt, thrust, and body rate at the sampled states. We use the speed bound to space samples so that every trajectory point lies within $\Delta s/2$ of a sample. Balls of radius $r+\Delta s/2$ then cover the swept volume (Lemma~\ref{lem:sample}). The onboard test operates within the camera band and reduces the radius near the origin (Section~\ref{sec:exec}). To catch obstacles missed in the current view, we also check the stop in each preceding field at its own capture pose.

\begin{remark}[Where safety rests]\label{rem:safety}
The trajectory head proposes and ranks stops, and Algorithm~\ref{alg:verify} decides which one to execute. The parameters of Table~\ref{tab:params} give $c\ge r_v+\rho$. If a swept volume lies in the camera band and passes at full radius, and no predicted bound in an intersected cone exceeds its label, Theorem~\ref{thm:main}(b) yields the clearance~\eqref{eq:event}. Corollary~\ref{cor:exec} extends it to the executed flight. Theorem~\ref{thm:risk} bounds the probability of a shortfall, and Proposition~\ref{prop:calib} characterizes the target of the predicted bounds.
\end{remark}

\emph{Cost and fallback.} Each retry shortens the range by the same factor until a minimum range is reached, so the number of trajectories tested per frame is bounded. If the tracking error exceeds the allowed deviation, planning restarts from the odometry estimate.

\subsection{Implementation and training parameters}
\label{sec:implementation}\label{app:impl}

The network takes a $160\times512$ panoramic band. The encoder--decoder, cone head, and trajectory head contain 6.6\,M, 0.33\,M, and 0.68\,M parameters, respectively. A forward pass costs 2.8\,GMAC. We use the same C++ planner in flight and simulation. It runs without ROS.

\begin{table}[t]
\centering\scriptsize\setlength{\tabcolsep}{3pt}
\caption{Main parameters of the evaluated model.}
\label{tab:params}
\begin{tabular*}{\columnwidth}{@{\extracolsep{\fill}}ll@{}}
\toprule
Cones & 3072, of which 2288 in the band ($-45^\circ$ to $+51^\circ$); $\theta\le5.4^\circ$ \\
Distances & 27 levels from 0.3\,m to $\ell=11.4$\,m; $\gamma=1.15$ \\
Candidates & 36 anchors; endpoints within 10\,m \\
Dynamics & speed up to 4\,m/s; acceleration up to 4\,m/s$^2$ \\
Guidance & 9\,m lookahead; 0.3\,m margin; 2\,m/s$^2$ braking; 0.2\,s reaction \\
Verification & $\tau=0.9$; $r=0.11$\,m; $\Delta s\le5$\,cm; $\mathrm{tol}=1$\,cm; two preceding fields \\
Near origin & sample radius at most 0.9 times the distance to the origin \\
Margins & $m=0.25$\,m; $r_v=0.15$\,m; allowances $\rho=0.137$\,m, $\Delta_{\rm lab}=0.06$\,m \\
\bottomrule
\end{tabular*}
\end{table}

\section{Embedded System and Real-Scene Benchmark}
\label{sec:system}

\begin{figure*}[t]
  \centering
  \includegraphics[width=\textwidth]{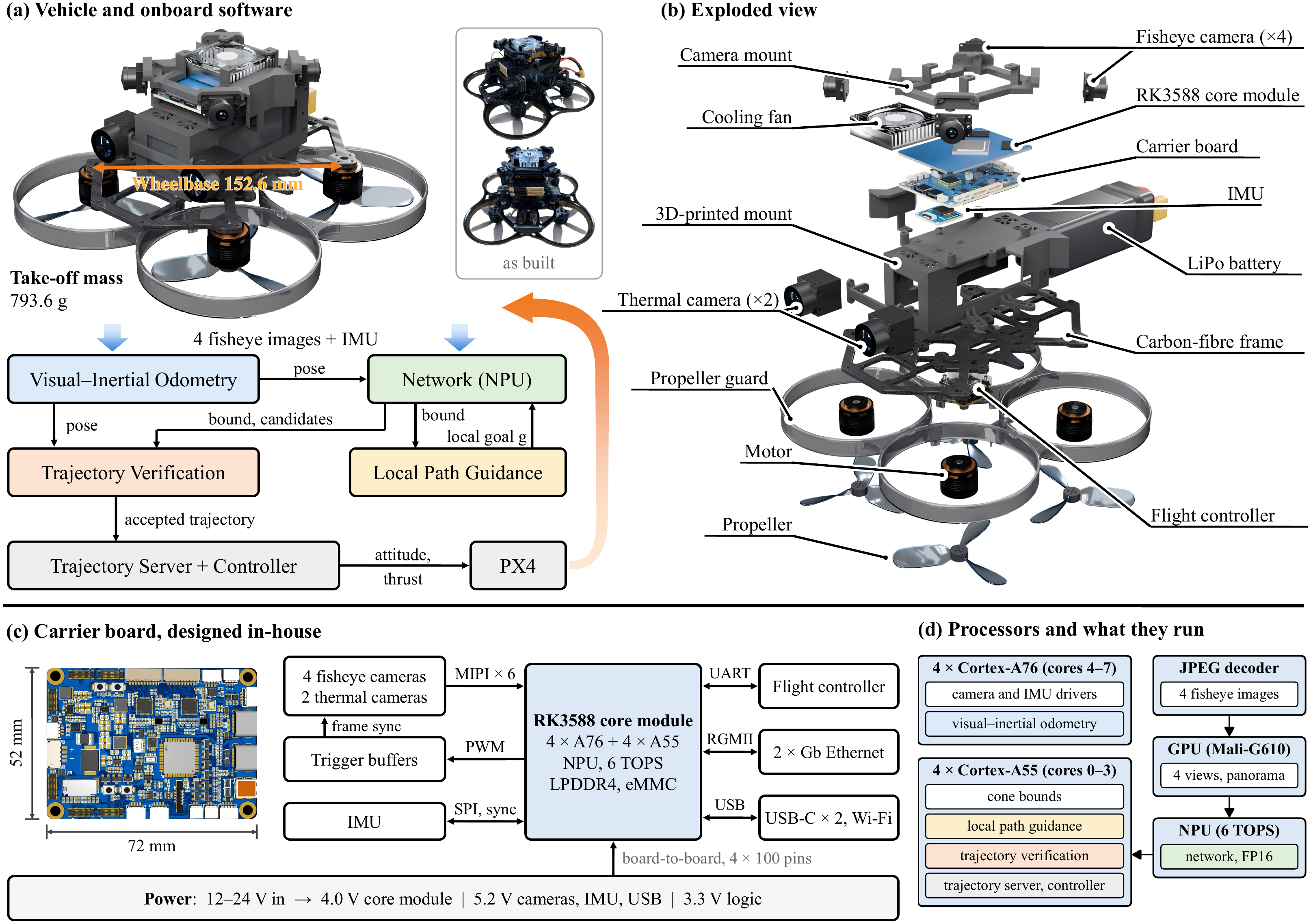}
  \caption{OmniCone flight platform. (a)--(b) The quadrotor navigates with four fisheye cameras. The two thermal cameras serve object recognition and are not used in this work. (c)--(d) A single RK3588 on a custom carrier board runs perception, planning, and control.}
  \label{fig:vehicle}
\end{figure*}

\subsection{Sensor head}
\label{sec:hardware}

We use the same sensor head for flight and helmet-mounted capture to preserve the aircraft's camera geometry in the digital twins (Figs.~\ref{fig:vehicle} and~\ref{fig:twin}(a)). A custom $72\times52$\,mm board integrates a commercial RK3588 core module, an IMU, and four color fisheye cameras with overlapping views along the airframe diagonals. A hardware clock synchronizes the cameras and IMU. We calibrate the cameras in Kalibr~\cite{furgale2013unified} using the Kannala--Brandt model~\cite{kannala2006generic}. The quadrotor has a 153\,mm wheelbase and a takeoff mass of 794\,g.

\subsection{Onboard processing and control}
\label{sec:budget}

\emph{Image processing and inference.} To reserve CPU capacity for odometry and control, we offload image processing and network inference. Each camera delivers $1920\times1200$ images at 30\,Hz, and the IMU samples at 300\,Hz. The hardware JPEG decoder and Mali-G610 GPU produce quarter-resolution views. As in training, we fill pixels occluded by the airframe with the nearest visible values. The GPU assembles the panoramic band. The 6-TOPS neural processor executes the encoder--decoder and both heads as a single half-precision graph exported by RKNN-Toolkit. The CPU converts the predicted survival curves into free-distance bounds.

\emph{Scheduling and control.} Image processing, inference, and planning run concurrently. Each stage buffers only the latest frame to keep observations current. Four Cortex-A76 cores run the camera and IMU drivers and estimate pose with OpenVINS~\cite{geneva2020openvins}. Four Cortex-A55 cores compute cone bounds and handle guidance, verification, and control (Fig.~\ref{fig:vehicle}(d)). A trajectory server samples the active reference and aligns yaw with velocity. A cascaded geometric controller sends thrust and attitude commands to PX4~\cite{meier2015px4}.

\subsection{Closed-loop simulation}

The closed-loop simulator renders the four camera views from the Gaussian representation~\cite{ye2024gsplat} of each digital twin (Section~\ref{sec:data-scenes}). Rendering runs in lockstep with the PX4 flight controller~\cite{meier2015px4} and a rigid-body model of the quadrotor~\cite{jacinto2023pegasus}. The simulator also models the IMU. Benchmark flights use ground-truth odometry (Section~\ref{sec:exp-setup}).

\subsection{Gaussian-splatting twins of real scenes}

\begin{figure*}[t]
  \centering
  \includegraphics[width=\textwidth]{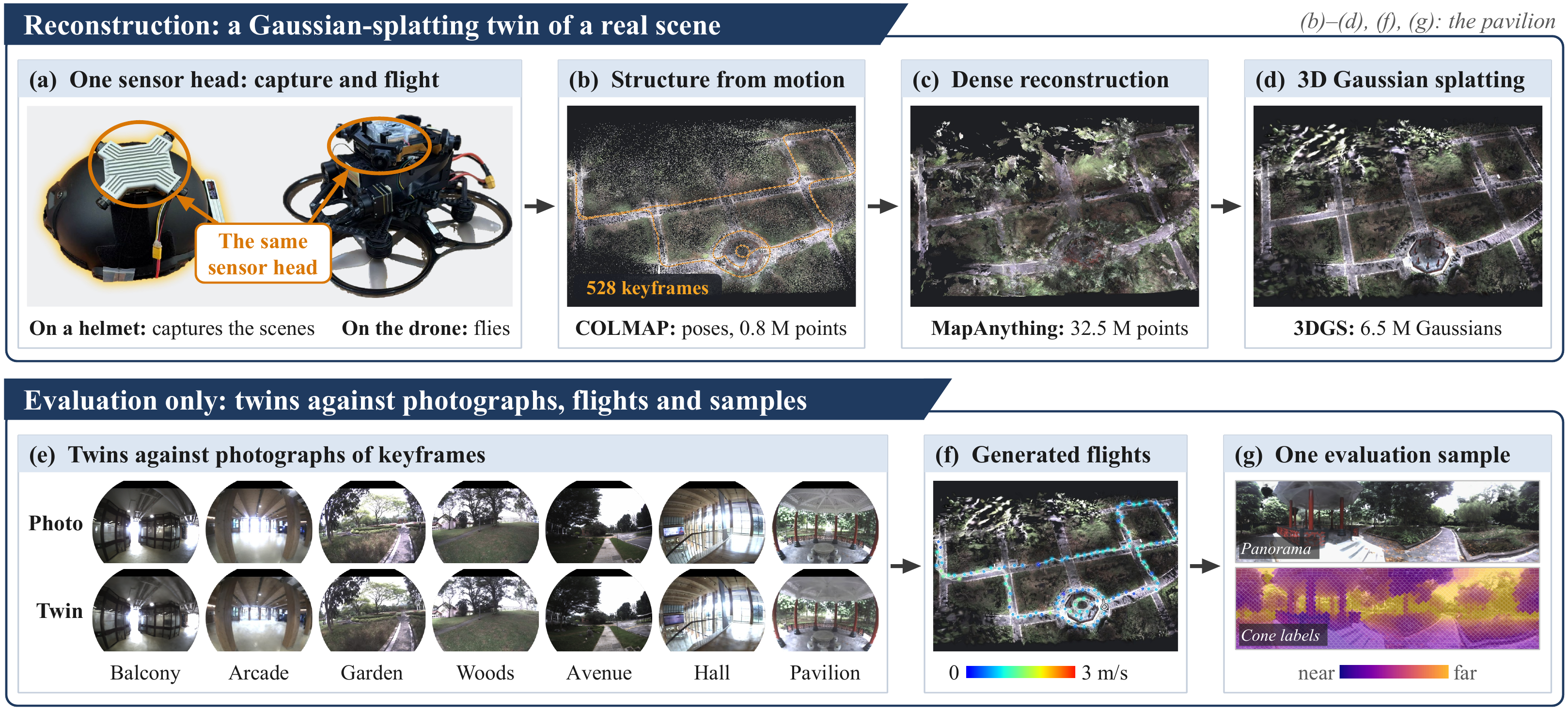}
  \caption{Digital twins for evaluation. (a)--(d) We reconstruct each scene from images captured with the flight cameras. (e) Photographs and renders share the same viewpoints. Colors encode flight speed in (f) and free distance in (g).}
  \label{fig:twin}
\end{figure*}

To obtain repeatable observations and dense geometric labels, we reconstruct each scene from a short walk with the flight sensor head mounted on a helmet (Fig.~\ref{fig:twin}). We initialize COLMAP~\cite{schoenberger2016sfm} with odometry estimates and refine the camera poses through structure from motion. MapAnything~\cite{keetha2025mapanything} provides a dense metric point cloud. We use the refined poses and depth supervision from the cloud to train a 3D Gaussian splatting model~\cite{kerbl2023gaussian} (Fig.~\ref{fig:twin}(b)--(d)).

Generated flights follow the capture path with lateral offsets, and half approach nearby walls. For each camera, 3DGUT~\cite{wu2025gut,ye2024gsplat} reproduces the calibrated fisheye projection~\cite{kannala2006generic}, fitted vignetting and response, and regions outside the sensor's view. We derive labels from the dense cloud after removing the operator and spurious points. At the capture poses, rendered images achieve a PSNR of 19--24\,dB relative to the corresponding photographs (Fig.~\ref{fig:twin}(e)).

\subsection{Real-scene dataset}
\label{sec:data-scenes}
\begin{figure}[!t]
  \centering
  \includegraphics[width=\columnwidth]{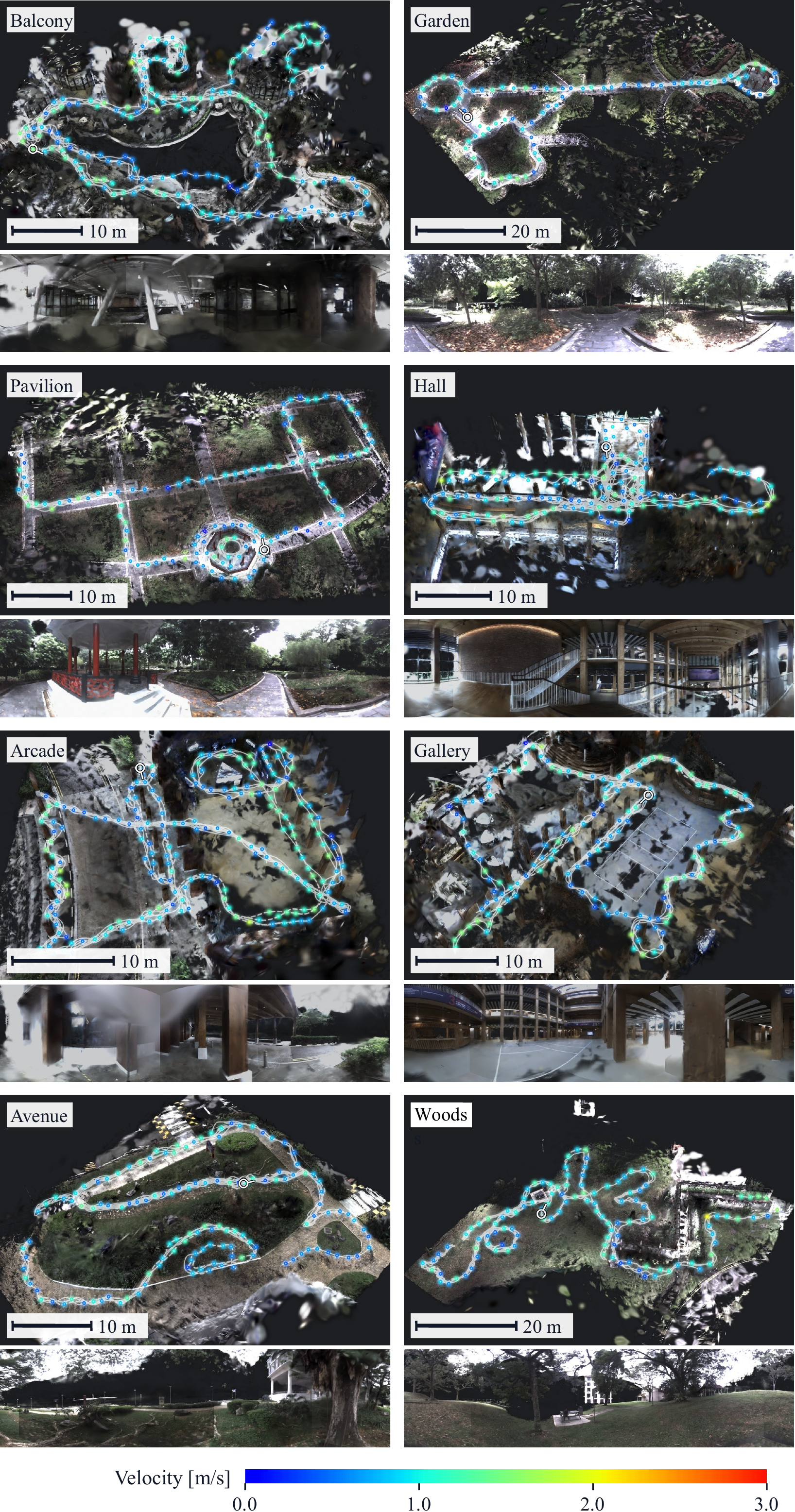}
  \caption{Generated flight paths in eight digital twins. Dot color encodes speed. Panoramas face the direction of travel at the marked points. Scale bars apply at floor level in the center of each view.}
  \label{fig:scenes}
\end{figure}
The eight digital twins span five sites, from pillared passages in a timber building to a wooded slope (Table~\ref{tab:prov}). Across the eight scenes, 35\,min of walking yielded 4503 keyframes, each containing four fisheye images. We generated 40 flights per twin (Fig.~\ref{fig:scenes}).

We excluded all images, flights, and labels from these sites during training, enabling zero-shot evaluation in every scene.

\section{Experiments}
\label{sec:exp}
We compare compact and dense geometry in closed-loop navigation, examine failure modes and flight-level clearance, and assess individual design choices through ablations. We then report performance in real flights.

\subsection{Experimental Setup}
\label{sec:exp-setup}

\emph{Zero-shot evaluation.} We evaluate closed-loop navigation in the eight twins listed in Table~\ref{tab:prov}. All were held out during training. Appendix~\ref{app:bench} describes task sampling and baseline settings.

\begin{table}[t]
\centering\footnotesize\setlength{\tabcolsep}{2.5pt}
\caption{Eight closed-loop scenes, 20 tasks each. Each keyframe contains four images. PSNR compares renders with capture images.}
\label{tab:prov}\label{tab:dataset}
\begin{tabular*}{\columnwidth}{@{\extracolsep{\fill}}llrrrr@{}}
\toprule
Environment & Scene & Keyframes & Walk & Gaussians & PSNR \\
 & & & (m) & (M) & (dB) \\
\midrule
Ring building & balcony & 926 & 369 & 10.0 & 21.2 \\
Park & garden & 536 & 274 & 8.0 & 19.7 \\
 & pavilion & 528 & 239 & 6.5 & 19.1 \\
Timber building & hall & 523 & 233 & 5.7 & 23.7 \\
 & arcade & 481 & 198 & 6.1 & 22.1 \\
 & gallery & 429 & 186 & 7.7 & 22.6 \\
Campus & avenue & 434 & 201 & 5.9 & 20.7 \\
Woods & woods & 646 & 314 & 10.5 & 19.6 \\
\midrule
All & 8 scenes & 4503 & 2014 & & \\
\bottomrule
\end{tabular*}
\end{table}

\begin{table*}[t]
\centering\footnotesize\setlength{\tabcolsep}{3pt}
\caption{Navigation on 160 tasks in eight twins. No method is trained or fine-tuned on the twins. $^\dagger$UniDepthV2-L~\cite{piccinelli2025unidepthv2} with released weights. Clearance is the 10th percentile of each flight's minimum clearance. Time per goal is the median over goal-reaching flights; processing time is measured on the simulation server. $^\star$Planner settings selected on development tasks; $^\S$CPU stereo matching.}
\label{tab:main}
\begin{tabular}{@{}>{\raggedright\arraybackslash}p{4.1cm}lrrrrrrrr@{}}
\toprule
Group & Method & Success & Coll. & Clear. & Time/goal & Speed & SPL & MACs & Processing \\
 & & (\%) & & (m) & (s) & (m/s) & & (G) & (ms) \\
\midrule
Proposed: cone field and verified stopping trajectories & \textbf{OmniCone}, $\tau=0.9$ & 95.0 & 6 & 0.27 & 8.8 & 1.78 & 0.77 & \textbf{2.8} & 32 \\
\midrule
Same cone field, planned in convex corridors & OmniCone with corridor planner, $\tau=0.9$ & 76.2 & 17 & 0.13 & 18.0 & 0.98 & 0.55 & 2.8 & 51 \\
\midrule
\multirow{5}{4.1cm}{\raggedright External baselines} & Dense depth$^\dagger$ + YOPO~\cite{lu2025yopov2} & 38.1 & 40 & 0.01 & 15.2 & 1.57 & 0.21 & 506\,+\,0.5 & 91 \\
 & Dense depth$^\dagger$ + EGO-Planner v2$^\star$~\cite{zhou2022swarm} & 50.0 & 77 & 0.02 & 9.7 & 1.22 & 0.49 & 506 & 83 \\
 & OmniNxt~\cite{liu2024omninxt} & 80.0 & 22 & 0.03 & 6.9 & 1.67 & 0.79 & SGBM$^\S$ & 159 \\
 & Rescaled depth~\cite{yang2025zeroshot} + EGO-Planner v2$^\star$~\cite{zhou2022swarm} & 34.4 & 101 & 0.01 & 9.7 & 1.15 & 0.34 & 121.5 & 88 \\
 & MonoSpheres~\cite{musil2025monospheres} & 20.6 & 89 & 0.01 & 52.3 & 0.48 & 0.10 & -- & 677 \\
\midrule
\multirow{2}{4.1cm}{\raggedright Same network, dense depth instead of the cone field} & Stage-1 depth + EGO-Planner v2, band & 56.2 & 47 & 0.04 & 6.4 & 1.47 & 0.54 & 2.3 & 40 \\
 & Stage-1 depth + EGO-Planner v2, forward & 52.5 & 66 & 0.01 & 6.8 & 1.59 & 0.52 & 2.3 & 29 \\
\midrule
\multirow{3}{4.1cm}{\raggedright True geometry of the twin in place of perception} & OmniCone, true free distances & 98.8 & 2 & 0.26 & 9.9 & 1.76 & 0.74 & -- & -- \\
 & True depth + EGO-Planner v2, band & 95.6 & 6 & 0.28 & 6.6 & 1.86 & 0.95 & -- & -- \\
 & True depth + EGO-Planner v2, forward & 68.1 & 51 & 0.01 & 7.6 & 1.70 & 0.66 & -- & -- \\
\bottomrule
\end{tabular}
\end{table*}

\emph{Tasks and execution.}\label{app:eval-details} Each task connects two capture keyframes 6--25\,m apart at a flight height of 1.8\,m, and the direct path passes within 0.15\,m of an obstacle. Each scene contributes nine random-pair tasks and eleven short detours around a single obstacle (Appendix~\ref{app:bench}). All methods share the start--goal pairs and initial headings and use ground-truth odometry from the simulator. A flight ends within 0.5\,m of the goal or after 180\,s.

\emph{Baselines.}\label{app:baselines}\label{sec:exp-baselines} No baseline is trained or fine-tuned on the twins. YOPO~\cite{lu2025yopov2} and EGO-Planner~v2~\cite{zhou2022swarm} plan on $90^\circ\times60^\circ$ forward depth from UniDepthV2-L~\cite{piccinelli2025unidepthv2}. OmniNxt~\cite{liu2024omninxt} builds its map from panoramic stereo on four neighboring fisheye pairs; we pair it with EGO-Planner~v2 because the original planner is unavailable. The landmark-rescaled baseline~\cite{yang2025zeroshot} rescales relative depth from Depth Anything~V2 Small~\cite{yang2024depthv2} for the same forward planner. MonoSpheres~\cite{musil2025monospheres} plans in free-space spheres built from monocular SLAM. The corridor baseline isolates the effect of the planning representation. It builds FIRI corridors~\cite{wang2024firi} from OmniCone's predicted bounds and optimizes GCOPTER~\cite{wang2022gcopter} trajectories within them, so both planners receive the same perception output. Appendix~\ref{app:bench} gives their settings.

\emph{Dense depth from the same backbone.} The depth branch of the stage-1 network (Section~\ref{sec:field-input}) feeds EGO-Planner~v2 on the full band and on a $90^\circ\times60^\circ$ forward view. It shares OmniCone's input and backbone but receives no near-obstacle fine-tuning. We repeat both views with true depth. These four rows and OmniNxt use the planner's default settings (Appendix~\ref{app:bench}).

\emph{Metrics.} We record a collision if the executed path comes closer than $r_v=0.15$\,m to an obstacle (Section~\ref{sec:problem}). Success requires reaching the goal without a collision. We detect unsafe flights (Section~\ref{sec:problem}) by sampling each accepted trajectory, including segments later replaced by replanning, at spacing at most $\Delta s$ and comparing the sampled clearance with $r_v+\rho+\Delta s/2$ (Table~\ref{tab:params}). A trajectory that passes this test is not unsafe.

SPL averages, over all tasks, the ratio of the shortest to the executed path length, capped at one and set to zero for failures~\cite{anderson2018evaluation}. The shortest route keeps a clearance of $r_v$.

\newcommand{\OmniFlightLegend}{%
  \par\smallskip
  {\footnotesize
   Free-distance bound ($\tau=0.9$)\enspace
   \textcolor{figred}{\rule[0.2ex]{1.1em}{0.5ex}}~Near\quad
   \textcolor{figblue}{\rule[0.2ex]{1.1em}{0.5ex}}~Far\qquad
   \textcolor{figgreen}{$\bullet$}~Verified\qquad
   \textcolor{figred}{$\boldsymbol{\times}$}~Rejected\qquad
   \textcolor{figgreen}{$\bigstar$}~Selected\par}}

\begin{figure*}[t]
  \centering
  \includegraphics[width=\textwidth]{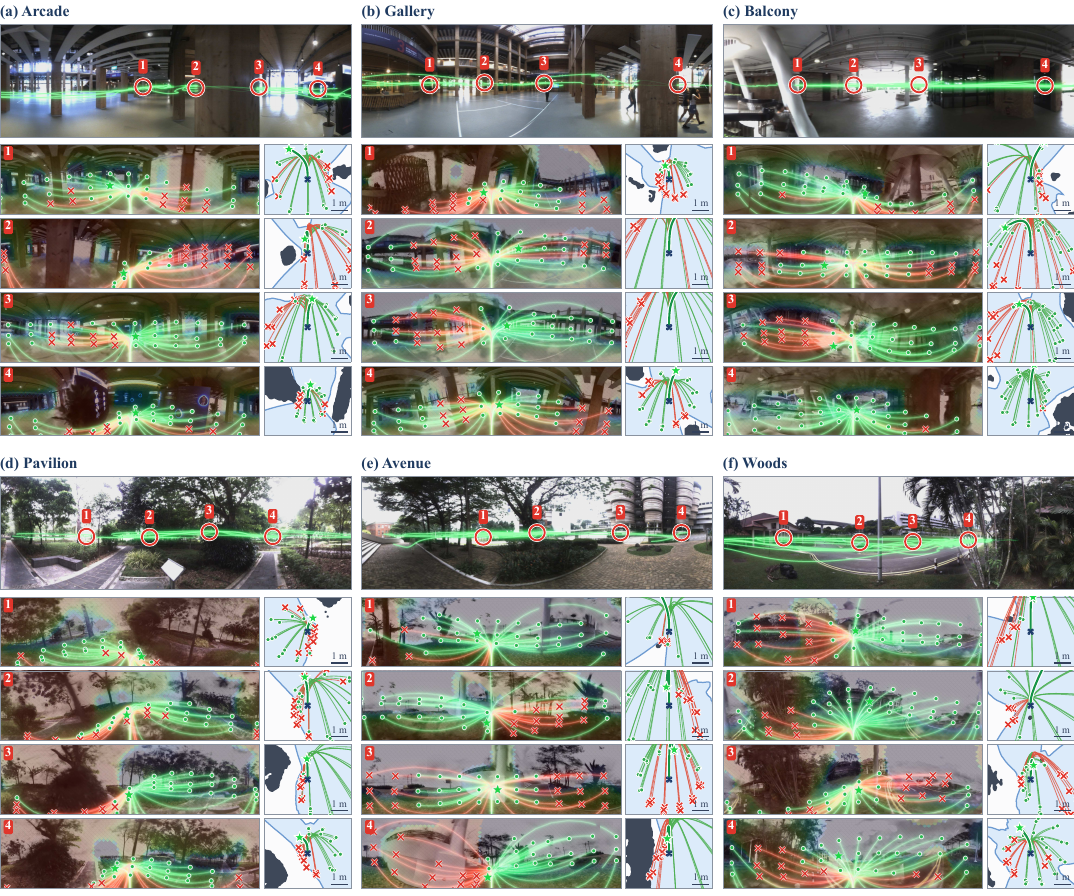}
  \OmniFlightLegend
  \caption{Example flights in six of the eight closed-loop scenes. Green paths at the top of each panel trace successful flights. Each numbered snapshot pairs a rendered panorama with an overhead map. Blue outlines mark free-space bounds at flight altitude.}
  \label{fig:gs}
\end{figure*}

\subsection{Navigation Performance}
\label{sec:exp-main}

\emph{System comparison.} OmniCone completed 152 of 160 tasks without collision ($95.0\,\%$, 95\,\% confidence interval 90--98\,\%) at a mean speed of 1.78\,m/s, with an SPL of 0.77 and 6 collisions (Table~\ref{tab:main}). OmniNxt, the strongest baseline, completed 128 tasks without collision ($80.0\,\%$) at 1.67\,m/s and collided in 22 flights. Its shorter paths yielded a slightly higher SPL. A paired comparison identified 30 tasks completed successfully only by OmniCone and 6 only by OmniNxt. The other external baselines achieved success rates of 20.6--50.0\,\% with 40--101 collisions.

\emph{Why the baselines fail.} We examined the first contact in each collision. With estimated forward depth, EGO-Planner~v2 collided mainly because of depth error: the planned path itself came within $r_v$ of the obstacle in 70 of 77 collisions with UniDepthV2-L and in 90 of 101 with landmark-rescaled depth, where the estimate placed the surface too far away. Most of these flights still reached the goal, so the planner found a route but with insufficient clearance. With true forward depth, the planned path did so in only 19 of 51 collisions, and the narrow view became the limit. OmniNxt pairs the same planner with panoramic stereo and succeeded in $80.0\,\%$ of the tasks, above both estimated ($50.0\,\%$) and true ($68.1\,\%$) forward depth. Its wider coverage thus outweighed the error of its short stereo baselines, which limits accuracy at longer ranges.

YOPO most often failed to stop at the goal: 59 flights neither collided nor arrived, and 46 of them came within 1.5\,m of the goal but kept circling it at the fixed speed of its motion primitives. MonoSpheres received infrequent map updates, advanced slowly, and often reached the time limit. OmniCone checks each proposed stop against conservative free-distance estimates from consecutive views before accepting it (Remark~\ref{rem:safety}).

\emph{Panoramic coverage and navigation.} The benefit of wider coverage depended on depth quality. With true depth, extending the forward view to the full band gave EGO-Planner~v2 44 more collision-free arrivals and reduced collisions from 51 to 6 (Table~\ref{tab:main}). With stage-1 depth, the same change yielded only six additional successes, and the reference itself usually ran into the obstacle. Depth errors thus limited the benefit of wider coverage.

OmniCone completed 152 tasks without collision, one fewer than EGO-Planner~v2 with true panoramic depth. On the same panoramic input as stage-1 depth, the learned field and verified stopping trajectories yielded 62 more successes for 0.5\,GMAC more per frame. This compares complete systems. Without near-obstacle fine-tuning, OmniCone uses exactly the encoder weights of the stage-1 depth baseline and still yields 50 more successes (140 versus 90, Tables~\ref{tab:main} and~\ref{tab:component}).

\emph{Cone bounds and dense depth.} On 1091 frames from 31 flights, we reduced the stage-1 depth to the same cones. Where the nearest visible obstacle lies within 2\,m, the estimate exceeded the labeled free distance by more than 0.2\,m in $66\,\%$ of the cones with depth, $50\,\%$ with the median of the survival function, and $27\,\%$ with the bound at $\tau=0.9$. The lower quantile accounts for the larger part of this reduction.

\emph{Shared geometry for planning.} The corridor planner and OmniCone use the same field network and threshold. A convex corridor can restrict the planner to one side of an obstacle, whereas direct verification lets it evaluate both sides in the same field. With direct verification, successes rose from 122 to 152, median time to goal fell from 18.0 to 8.8\,s, and collisions fell from 17 to 6.

\emph{Flight-level risk.}\label{sec:exp-bench}\label{sec:flight-conformal}\label{app:risk-protocol} We evaluate the complete system, including $\tau=0.9$, with one flight per task and treat each flight as one trial, since frames and candidates within a flight are dependent. OmniCone recorded 47 unsafe flights in the 160 tasks, a one-sided 95\,\% Clopper--Pearson upper bound of $35.9\,\%$ on the rate of unsafe flights. Of these flights, 40 still succeeded: a reference can lack clearance on a segment that replanning later replaces, or by less than the tracking allowance $\rho$. With true free distances, the count falls to 3, so most unsafe references arise from overestimated bounds rather than from the geometric test. All 6 collisions occurred in unsafe flights: before contact, the reference came within 0.14--0.28\,m of the obstacle, less than the required $r_v+\rho$. The corridor planner recorded 96 unsafe flights (upper bound $66.5\,\%$). These bounds apply to the fixed systems under the task distribution of the benchmark.

\begin{figure*}[t]
  \centering
  \includegraphics[width=\textwidth]{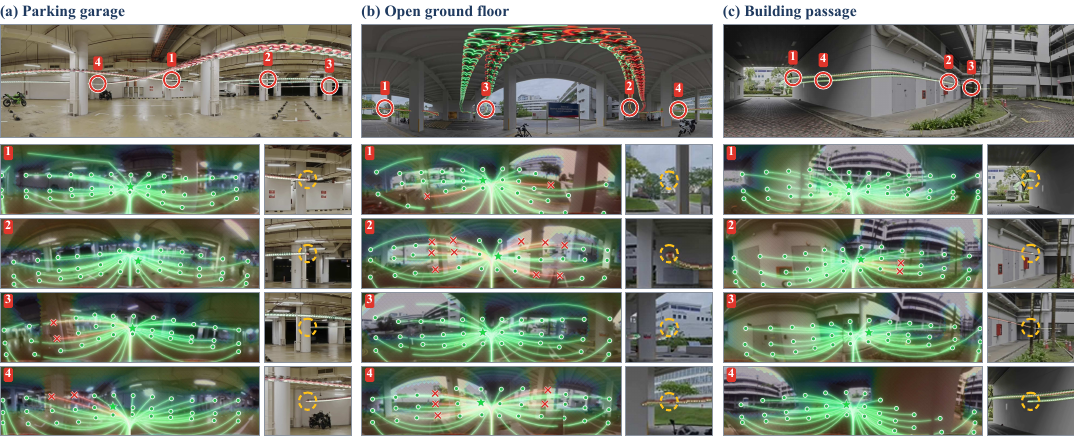}
  \OmniFlightLegend
  \caption{Real-world flights with OmniCone in three unseen environments. The top row shows the quadrotor at 0.05\,s intervals. Numbered pairs match onboard panoramas to external views. We recomputed the bounds and trajectories from recorded images.}
  \label{fig:real}
\end{figure*}

\subsection{Ablation Study}
\label{sec:exp-ablation}

\begin{table}[t]
\centering\footnotesize\setlength{\tabcolsep}{3pt}
\caption{Component studies on the same 160 tasks. Each row changes one element; $\tau=0.9$ unless stated. Best values are in bold. $^\ddagger$Also without near-obstacle fine-tuning.}
\label{tab:component}
\begin{tabular}{@{}lccccc@{}}
\toprule
Configuration & Successes & Coll. & Unsafe & Speed & Clear. \\
 & & & & (m/s) & p10 (m) \\
\midrule
\textbf{Full method} & \textbf{152} & \textbf{6} & 47 & 1.78 & 0.27 \\
\midrule
\multicolumn{6}{@{}l}{\emph{Planning}} \\
w/o online verification & 106 & 54 & 124 & \textbf{1.99} & 0.01 \\
w/o preceding fields & 142 & 18 & 62 & 1.80 & 0.13 \\
w/o guidance & 147 & 12 & 58 & 1.74 & 0.22 \\
w/o guidance vote & 141 & 15 & 52 & 1.76 & 0.19 \\
\midrule
\multicolumn{6}{@{}l}{\emph{Learning}} \\
w/o verification loss & 34 & 76 & 135 & 1.83 & 0.01 \\
w/o near-obstacle fine-tuning & 140 & 18 & 59 & 1.75 & 0.15 \\
Cones from stage-1 depth$^\ddagger$ & 123 & 37 & 96 & 1.83 & 0.02 \\
w/o frozen encoder & 145 & 12 & 54 & 1.74 & 0.19 \\
Direct free-distance regression & 143 & 12 & 55 & 1.72 & 0.19 \\
\midrule
\multicolumn{6}{@{}l}{\emph{Threshold}} \\
$\tau=0.5$ & 125 & 35 & 80 & 1.90 & 0.02 \\
$\tau=0.98$ & 121 & 10 & \textbf{42} & 1.33 & \textbf{0.28} \\
\bottomrule
\end{tabular}
\end{table}

\begin{table}[t]
\centering\footnotesize\setlength{\tabcolsep}{3pt}
\caption{Survival head and direct regression on 1191 held-out simulated frames. Over-est.: bound above label by more than 5\,cm, obstacles within 3\,m (near: 1\,m). Free space: summed bounds over summed labels, capped at 3\,m. Right: regression shrunk by its gap to the median.}
\label{tab:regression}
\begin{tabular}{@{}llccccc@{}}
\toprule
 & & \multicolumn{3}{c}{Bound used in flight} & \multicolumn{2}{c}{At 1\,\% over-est.} \\
\cmidrule(lr){3-5}\cmidrule(l){6-7}
Head & Fine-tuned & Over-est. & Near & Free space & Free space & Near \\
\midrule
Survival & no & 10.8\,\% & 19.5\,\% & 0.94 & 0.76 & 2.1\,\% \\
Regression & no & 11.2\,\% & 18.7\,\% & 0.94 & 0.79 & 3.1\,\% \\
Survival & yes & 8.7\,\% & 16.0\,\% & 0.93 & 0.80 & 2.4\,\% \\
Regression & yes & 18.9\,\% & 25.9\,\% & 0.95 & 0.80 & 3.4\,\% \\
\bottomrule
\end{tabular}
\end{table}

\emph{Online verification.} Without online verification, the planner executed the top-ranked dynamically feasible stop. All 160 flights reached the goal, but 54 collided, and successes fell to 106 (Table~\ref{tab:component}). Learned proposals alone thus do not ensure clearance, even when trained with the verification-aware loss.

\emph{Verification-aware training.}\label{sec:exp-active}\label{sec:exp-ablation-closed} Without $L_{\rm ver}$, only 34 tasks succeeded, although the online verifier stayed in place (Table~\ref{tab:component}). The head kept proposing stops beyond the predicted bounds. Verification shortens such a stop but keeps its rank, so a short stop took precedence over a lower-ranked motion that would make greater progress (Remark~\ref{rem:errors}). In the first planning cycle, before the flights diverge, verification shortened 129 of the 160 selected stops without the loss and 59 with it. The vehicle advanced toward obstacles in small increments, collided in 76 tasks, and often failed to reach the goal.

\emph{Guidance and verification across frames.} Guidance had a small effect on success: with the anchors directed toward the mission goal, 147 tasks still succeeded. Removing the vote reduced successes by eleven, as a single erroneous free observation could persist in the map. Using only the current field for verification gave 142 successes and 18 collisions. Earlier fields provide another opportunity to detect an obstacle missed in the current view.

\emph{Training the field.} Omitting near-obstacle fine-tuning tripled collisions. Expert trajectories offer few close views of obstacles, and the survival head trained without these additional views overestimated free distance more often near surfaces (Table~\ref{tab:regression}). Updating the encoder throughout stage~2 also had a small effect (145 successes), and we keep it frozen to retain the pretrained features.

\emph{Learned cones or cones from depth.} We replaced the predicted cones with cones computed from the stage-1 depth by the label pipeline and kept the proposals, guidance, and verification. With the same encoder weights, successes fell from 140 to 123 and collisions rose from 18 to 37 (Table~\ref{tab:component}). Learning the cone distance directly and using its lower quantile thus improve navigation beyond dense depth.

\emph{Survival head or direct regression.} Regressing each cone's log free distance at quantiles 0.1 (verification) and 0.5 (guidance) with the pinball loss, with the backbone, data, and training stages unchanged, gave 143 successes and 12 collisions. Before near-obstacle fine-tuning, both heads overestimated equally often and flew alike (Table~\ref{tab:regression}). Fine-tuning lowered the overestimation of the survival head but raised that of the regressed quantile, which is fitted at a single level. At equal overall overestimation, the survival head still overestimated less often near obstacles, where the vehicle has the least room to brake. Its survival curve also permits queries at any range and threshold (Remark~\ref{rem:survival}).

\emph{Risk threshold.} Lowering $\tau$ extends the free-distance bounds. At $\tau=0.5$, the vehicle flew faster and accepted stops that extended into obstacles, increasing collisions to 35. Raising $\tau$ tightens the bounds. At $\tau=0.98$, the verifier frequently rejected all stops, the vehicle slowed or halted, and successes fell to 121. Collisions also increased. Each accepted motion changes the next viewpoint, so nested free regions within a frame need not yield a monotonic change in flight-level risk. Among the thresholds tested, $\tau=0.9$ yielded the most successes.

\emph{Clearance to rest.} Substituting true free distances for the predicted bounds yielded six additional successes and four fewer collisions (Table~\ref{tab:main}). Unsafe flights fell from 47 to 3. With exact distances, the geometric test thus rarely accepts an unsafe stop.

\subsection{Real-World Flights}
\label{sec:exp-flight}\label{sec:exp-deploy}\label{sec:exp-onboard}

\emph{Onboard flight performance.} In a parking garage, our 794\,g quadrotor (Fig.~\ref{fig:vehicle}) reached 3.14\,m/s while a single RK3588 ran the full OmniCone navigation pipeline at 10\,Hz~\cite{rockchip2021rk3588}.

The quadrotor navigated safely among the garage columns, across the open ground floor of a building, and through a covered passage (Fig.~\ref{fig:real}). All three environments were unseen during training.

\emph{Availability of stopping trajectories.} One verified candidate suffices to update the active reference. Replaying the three flight logs at $\tau=0.9$ with a local goal 2.5\,m ahead on the flown path, 98.2--99.5\,\% of frames had at least one verified stopping trajectory (Table~\ref{tab:real}), even on the open ground floor, where only 84.8\,\% of candidates passed. In Fig.~\ref{fig:real}(b2), the verifier rejects trajectories beyond the free space near the columns and accepts one through the opening between them. The longest gap without a verified candidate was 0.8\,s, during which the vehicle kept its active reference (Section~\ref{sec:verify}).

\begin{table}[t]
\centering\footnotesize\setlength{\tabcolsep}{2.5pt}
\caption{Real flights. Speed: mean/maximum. Passing frames have at least one candidate that passes verification; both passing rates are measured on replay.}
\label{tab:real}
\begin{tabular}{@{}lccccc@{}}
\toprule
Flight & Time & Path & Speed & Passing & Passing \\
 & (s) & (m) & (m/s) & frames (\%) & cand.\ (\%) \\
\midrule
(a) Parking garage & 77.6 & 130 & 1.68 / 3.14 & 99.5 & 95.3 \\
(b) Open ground floor & 95.4 & 170 & 1.78 / 2.31 & 98.5 & 84.8 \\
(c) Building passage & 72.9 & 98 & 1.34 / 1.92 & 98.2 & 90.2 \\
\bottomrule
\end{tabular}
\end{table}

\section{Conclusion}
\label{sec:conclusion}\label{sec:discussion}
OmniCone uses dense depth to train a network that predicts a compact field of directional free distances. On board, guidance, trajectory generation, and verification share this field, so the planner can evaluate multiple stopping trajectories without repeating visual inference. Our analysis identifies the radial extent required in each intersected cone and bounds the additional clearance needed at finite resolution. We trained the 2.8\,GMAC network on simulated scenes and public panoramas and evaluated it without fine-tuning in digital twins of eight real scenes captured with the flight sensor head. OmniCone completed $95.0\,\%$ of 160 closed-loop tasks without collision. In 47 flights, at least one accepted trajectory lacked the required clearance. In three real flights at unseen sites, OmniCone ran at 10\,Hz alongside odometry and control on a single RK3588. On replay, more than 98\,\% of recorded frames yielded at least one verified stopping trajectory.

\bibliographystyle{IEEEtran}
\bibliography{refs}

\appendices

\section{Proofs}
\label{app:proofs}\label{app:calib}

\begin{proof}[Proof of Theorem~\ref{thm:main}]
For (a), compactness of each nonempty intersection $\mathcal{T}\cap\mathcal{C}_j$ ensures that some point attains $H_j$. Containment gives the strict inequality at this point. Conversely, $|x|\le H_j$ for each swept-volume point $x$ and each cone containing it, so the inequalities imply containment. The swept volume thus lies outside $O\oplus B_m$. If a trajectory center were within $m+r$ of an obstacle, moving at most $r$ toward a nearest obstacle would yield a swept-volume point within $m$ of $O$, a contradiction.

For (b), let $\Delta=\Delta_{\rm lab}+\mathrm{tol}$. If $\operatorname{dist}(0,O)<m$, a neighborhood of the origin lies in $O\oplus B_m$, so $d_j^\star=0$ in every cone. The swept volume contains a point of range at least $r$. In a cone containing it, $H_j\ge r>\Delta\ge d_j^{\rm lab}+\mathrm{tol}$, which contradicts the hypothesis. Hence $\operatorname{dist}(0,O)\ge m$. Each swept-volume point $y$ satisfies $|y|\le d_j^\star+\Delta$ in every containing cone. Move $y$ toward the origin by $\Delta+\varepsilon$, stopping at the origin if necessary. If the new point is nonzero, its range is strictly below $d_j^\star$, so it lies outside $O\oplus B_m$ and has clearance at least $m$. At the origin this holds by the first step. The 1-Lipschitz property of distance gives $\operatorname{dist}(y,O)\ge m-\Delta-\varepsilon$. Letting $\varepsilon\downarrow0$ and applying the argument in (a) gives centerline clearance of at least $m-\Delta+r$. Smaller clearance implies a label violation, so acceptance requires $d_j(\tau)\ge H_j-\mathrm{tol}>d_j^{\rm lab}$ in some cone.
\end{proof}

\begin{proof}[Proof of Proposition~\ref{prop:resolution}]
Since $H_j\le\beta_j$, $\mathcal{R}\subseteq\mathcal{S}$. Let $x\neq0$ be a point of $\mathcal{S}$ in cone $j$, and let $x^\star\in\mathcal{T}\cap\mathcal{C}_j$ attain $|x^\star|=H_j$. Then $y=(|x|/\beta_j)\,x^\star$ lies in $\mathcal{R}$. The angle between $x$ and $x^\star$ is at most $\theta$, so the law of cosines gives
\[
|x-y|^2\le(|x|/\beta_j)^2\bigl[(\beta_j-H_j)^2+4\beta_jH_j\sin^2(\theta/2)\bigr]\le\delta^2.
\]
This proves the second inclusion and the separation claim. Refinement restricts the maximization defining $H_j$, and rounding preserves order. Each child envelope therefore lies inside its parent. Restricting the infimum in~\eqref{eq:dstar} cannot decrease the free distance.
\end{proof}

\begin{proof}[Proof of Theorem~\ref{thm:risk}]
By Theorem~\ref{thm:main}(a), containment fails on the union of the shortfall events. The union contains each event, which gives the lower bound. The union bound gives the upper bound.
\end{proof}

\begin{proof}[Proof of Lemma~\ref{lem:sample}]
By the triangle inequality, every point of $\mathcal{T}$ lies in one of the balls, so its range satisfies the bound of every cone that contains it.
\end{proof}

\begin{proof}[Proof of Proposition~\ref{prop:calib}]
Condition throughout on the network input. The range levels split the label distance into the $K$ intervals $[r_{k-1},r_k)$, and interval $K+1$ denotes labels at the horizon. Let $P_k$ be the probability of interval $k$ after weighting by $w/E[w]$. The expected weighted loss equals $E[w]\sum_kP_k(-\log\hat P_k)$, where $\hat P_k$ is the interval probability implied by the predicted hazards. By Gibbs' inequality, $\hat P=P$ minimizes it, and~\eqref{eq:survival} can represent $P$. Summing $P$ over the intervals beyond $r_k$ gives the equality in~\eqref{eq:calib}. Since $w$ is nonincreasing, its mean over labels below $r_k$ is at least its mean over labels at or above $r_k$. The overall mean $E[w]$ is a convex combination of the two, so $E[w]\ge E[w\mid d_j^{\rm lab}\ge r_k]$.
\end{proof}

\section{Implementation Details}
\label{app:impl-details}

\emph{Training data.} The Isaac Sim scenes are Construction Site, Old Church, After the Rain, Hintze Hall, Railtrack Forest, Disaster City, and two warehouses. Each expert flight connects two random points and follows a clearance-favoring path. We retain frames at regular intervals of distance, rotation, and time and add two poses with random lateral, vertical, and yaw perturbations. Most near-obstacle poses lie within 1\,m of an obstacle other than the floor and the rest farther away, with a wide range of tilts.

\emph{Stage 1.} We train the EG360 encoder--decoder for 40\,k iterations with a one-cycle schedule. Each step pairs equal numbers of simulated frames and public panoramas. We randomly tilt each panorama, render it through the four virtual fisheye cameras, apply the vehicle's occlusion mask, and resample the images into the panoramic band. This reproduces the same input geometry for both sources. We split 16\,612 panoramas into 16\,293 training and 319 validation images and hold out 1191 simulated frames.

\emph{Stage 2.} We train the cone head for three epochs, again pairing simulated flight frames with panoramas. The simulator provides exact cone labels. For a panorama, we back-project the DAP depth and inflate each visible point by a ball of radius $m$. The label is the distance to the nearest inflated point in the cone. Only visible surfaces contribute. We apply~\eqref{eq:cone-loss} to the cones in view and binary cross-entropy to the obstacle evidence using depth targets on the grid. The range levels are geometrically spaced up to the horizon $\ell$ (Table~\ref{tab:params}). Cones without an obstacle up to $\ell$ count as free to the horizon. We interpolate $\hat S_j$ linearly in log distance between positive levels and linearly in distance from $\hat S_j(0)=1$ to $\hat S_j(r_1)$, so the bound can approach zero.

\emph{Near-obstacle fine-tuning.} We sample the near-obstacle poses in Hintze Hall, Old Church, After the Rain, Disaster City, and the two warehouses. Together with a subset of the expert flight frames, they yield 53\,887 simulated frames for one epoch with the same mix of simulated frames and panoramas. The encoder uses a lower learning rate than the cone head.

\emph{Stage 3.} With the field network frozen, we train the trajectory head for 20 epochs on simulated frames of the fine-tuning set, using AdamW with cosine annealing. Most sampled local goals lie at the planning horizon and the rest closer. The geometric costs use samples at equal time intervals, with the duration held fixed when differentiating with respect to $p_f$. The verification-aware loss~\eqref{eq:ver-loss} uses the verifier's threshold $\tau$.

\emph{Interpolating the field.} With unit cone axes $u_j$, the soft minimum in~\eqref{eq:ver-loss} is
\begin{equation}
\tilde d(p)=-b\log\frac{\sum_j\exp\bigl(\kappa\,u_j^\top p/|p|-d_j(\tau)/b\bigr)}{\sum_j\exp\bigl(\kappa\,u_j^\top p/|p|\bigr)},
\label{eq:soft-field}
\end{equation}
where $\kappa=400$ sets the angular concentration and $b=0.08$\,m the width of the soft minimum. The normalization preserves a constant field.

\emph{Endpoint and score supervision.} The endpoint cost is a weighted sum of the label penalty, $L_{\rm ver}$, the smoothness cost, and a guidance loss, with weights 1, 1, 0.1, and 0.25. The guidance loss is the smooth $L_1$ loss between the goal range and the endpoint displacement along the anchor direction, plus half the norm of the perpendicular displacement. The score target omits the label penalty, measures guidance along the local goal direction, and uses weights 1, 0.1, and 2 for the remaining terms. We minimize the sum of the endpoint cost and the smooth $L_1$ regression loss on the detached score target, averaged over anchors.

\emph{Cost terms.} We use $Q=32$ samples and a hinge width of 0.05\,m. The label penalty equals one at 0.3\,m from an obstacle and decays with a length of 0.15\,m. The smoothness cost integrates squared acceleration and jerk, each normalized by a power of the speed limit. We evaluate it at the selected duration and pass the gradient through the time rule, so a longer motion is not penalized as if its duration were fixed.

\section{Benchmark and Baseline Details}
\label{app:bench}

\emph{Closed-loop benchmark.} The eight scenes in Table~\ref{tab:prov} each contribute 20 tasks (160 in total). We randomly draw blocked keyframe pairs with a feasible route within 5\,m of the capture walk. All methods share each task's random initial heading. For short detours, we take the first eleven distinct pairs per scene whose direct path is blocked over at most 1\,m, whose shortest route deviates from it by at most 2\,m, and whose first obstacle lies at least 1.5\,m from the start. In Woods, only nine pairs qualify among 46 eligible keyframes, so we reverse two.

\emph{Endpoint shortening.} At the first planning cycle, the two heads see the same initial scene. We record how much verification shortens the range of each selected endpoint, measured from the switch position (Section~\ref{sec:verify}). A proposal accepted at full range contributes zero to the median. This measure captures the change to the planned stop, which a later update can replace before the vehicle reaches it.

\emph{Cone resolution.}\label{sec:exp-res} To isolate the loss from angular aggregation, we replace the predicted bounds with true free distances on 2000 frames from 64 validation flights, eight per twin, with starting clearance at least 0.32\,m, and reconstruct the corridor and trajectory at each resolution (Table~\ref{tab:res}). For the deployed cones, the angular deviation of Proposition~\ref{prop:resolution} without rounding is below $9.5\,\%$ of $H_j$. Refining the deployed 3072 cones to 49\,152 adds 0.13\,m of mean progress along the local goal direction, and no twin gains more than 0.19\,m. Refining only within $30^\circ$ of the goal direction gives nearly the same progress with one eighth as many outputs. The timings are for this geometric diagnostic, not the deployed network.

\begin{table}[t]
\centering\footnotesize\setlength{\tabcolsep}{3pt}
\caption{Cone resolution with true free distances in the eight twins. Progress is along the local goal direction; mixed partitions refine near that direction. Crossed counts the cones a trajectory intersects; time is per frame.}
\label{tab:res}
\begin{tabular*}{\columnwidth}{@{\extracolsep{\fill}}lrrrr@{}}
\toprule
Partition & Outputs & Progress & Crossed & Time \\
 & & (m) & & (ms) \\
\midrule
Uniform, deployed & 3072 & 4.96 & 49 & 10--17 \\
Uniform & 12\,288 & 5.06 & 83 & 23--29 \\
Uniform & 49\,152 & 5.09 & 131 & 67--99 \\
Mixed, finer within $20^\circ$ & 3348 & 5.03 & -- & -- \\
Mixed, finest within $30^\circ$ & 6153 & 5.08 & -- & -- \\
\bottomrule
\end{tabular*}
\end{table}

\emph{Closed-loop baselines.} YOPO uses its released weights at our speed limit. The released implementation declares arrival within 5\,m of the goal; we apply the common criterion of 0.5\,m. OmniNxt's panoramic stereo uses semi-global matching on four neighboring fisheye pairs. VIO provides landmarks for the landmark-rescaled baseline, which uses the released weights of Depth Anything~V2 Small and the authors' monotonic spline~\cite{yang2025zeroshot}, with a lower minimum landmark count per view. MonoSpheres~\cite{musil2025monospheres} maps and plans from the front camera's landmarks and poses. Its released configuration targets a larger vehicle. To fit indoor passages, we reduce the minimum sphere radius and planning clearance from 1.6 to 0.6\,m and the vehicle radius from 0.8 to 0.3\,m. Until the goal enters the map, its distance augments the frontier cost. Once mapped, the goal becomes the planning target. MonoSpheres keeps the authors' limits of 1\,m/s and 1\,m/s$^2$; we replace its trajectory generator with a path follower and restrict exploration to the same height band as EGO-Planner~v2.

The corridor baseline grows each FIRI corridor around a segment toward the local goal, limited by the bound in that direction, and offsets its faces inward by $r$. GCOPTER replans a minimum-snap trajectory with a braking tail under the same speed limit as OmniCone, and trajectories without a stopping tail are rejected. The same-backbone depth baseline passes points within 4.5\,m to EGO-Planner~v2 with its default limits of 4\,m/s and 6\,m/s$^2$ and 0.1\,m inflation, for both views and for true depth. In every configuration, the planner's optimizer targets another 0.1\,m of clearance from the inflated map, so the default setting aims for 0.2\,m from obstacles, above $r_v=0.15$\,m.

We tune EGO-Planner~v2 on 14 separate development pairs for the forward UniDepthV2-L baseline. The resulting speed, acceleration, and inflation settings are 1.5\,m/s, 2.5\,m/s$^2$, and 0.3\,m. The landmark-rescaled baseline shares these settings. OmniNxt uses the same default settings as the same-backbone baseline.

\emph{Computation.} Forward-view inference costs 506\,GMAC for UniDepthV2-L (354\,M parameters) and 121.5\,GMAC for Depth Anything~V2 Small (25\,M).

\end{document}